\pdfoutput=1
\documentclass[11pt]{article}

\usepackage[preprint]{acl}

\usepackage{times}
\usepackage{latexsym}

\usepackage[T1]{fontenc}

\usepackage[utf8]{inputenc}

\usepackage{microtype}

\usepackage{inconsolata}
\usepackage{booktabs}
\usepackage{multirow}
\usepackage{makecell}

\usepackage{graphicx}
\usepackage{tikz}
\usepackage{pgfplots}
\pgfplotsset{compat=1.18}

\usepackage{tcolorbox}
\tcbuselibrary{breakable}
\usepackage{enumitem}
\usepackage{xcolor}

\newcounter{promptbox}
\newcommand{\promptboxcaption}[2]{%
    \refstepcounter{promptbox}%
    \label{#1}%
    \smallskip\noindent\textbf{Listing~\thepromptbox:} #2\par\smallskip
}

\newtcolorbox{annotmanual}{
    colback=white,
    colframe=black!50,
    boxrule=0.5pt,
    arc=3pt,
    left=8pt,
    right=8pt,
    top=8pt,
    bottom=8pt,
    breakable,
    before upper={\setlength{\parskip}{4pt plus 1pt}
                  \setlength{\parindent}{0pt}},
}

\title{Scale or Scrutiny? Evaluating a Conversational Fact-Checking Assistant with LLM Simulators and Professional Fact-Checkers}

\author{
 \textbf{Ivan Vykopal\textsuperscript{1,2}},
 \textbf{Michal Gregor\textsuperscript{2}} and
 \textbf{Marián Šimko\textsuperscript{2}}
\\
 \textsuperscript{1}Faculty of Information Technology, Brno University of Technology, Brno, Czech Republic
 \\
 \textsuperscript{2}Kempelen Institute of Intelligent Technologies, Bratislava, Slovakia
 \\
 \texttt{\{name.surname\}@kinit.sk}
 \\
}

\begin{document}
\maketitle

\begin{abstract}
Conversational AI assistants can support professional fact-checkers by retrieving source-attributed evidence across multi-turn dialogues, but high-stakes use requires evaluation that is both thorough and scalable, which neither costly human studies nor single-turn automated tests provide alone. We present the first evaluation of a conversational fact-checking assistant that pairs multilingual LLM simulation (1,000 conversations in ten languages) with a study involving six professional fact-checkers. Credibility filtering and re-ranking of web evidence nearly eliminate claims grounded in disinformation sources while preserving credible groundedness, making it a practical safety intervention. Simulated fact-checkers asked longer, less targeted questions than experts (38.9 vs.\ 15.7 words), and failure modes experts identified, such as contextual narrowness, conversation drift, and cross-turn inconsistency, did not emerge in simulation; as the settings also differ in claim source and database state, we treat this gap as indicative. Simulation suits scalable iteration, but expert review remains essential before deployment.
\end{abstract}

\section{Introduction}

The volume of misleading content online surpasses the verification capacity of professional fact-checkers, and the simultaneous spread of claims across multiple languages exacerbates this challenge~\cite{10.1145/3555143}. Automated fact-checking has progressed from retrieving previously fact-checked claims~\cite{kazemi-etal-2021-claim, pikuliak-etal-2023-multilingual,guo-etal-2022-survey} to end-to-end veracity prediction~\cite{xie-etal-2025-fire,LOPEZJOYA2025110746}, yet these systems typically produce a single verdict per claim. In practice, effective verification requires multi-turn dialogue, in which fact-checkers identify inconsistencies, seek clarifications, and update their assessments as new evidence emerges. Conversational AI assistants can support this process by retrieving source-attributed evidence on demand and maintaining contextual continuity throughout the investigation~\cite{zaib-etal-2022-conversational}. However, rigorous and scalable evaluation of such systems remains an unresolved issue.

Human evaluation with professional fact-checkers yields a reliable signal but is costly and cannot scale to thousands of conversations. LLM-based user simulators offer a cost-effective alternative: they are multilingual, reproducible, and have been validated for conversational recommendation and educational tutoring~\cite{yoon-etal-2024-evaluating,bougie-watanabe-2025-simuser}. Their applicability to fact-checking, where expert critical scrutiny, domain reasoning, and methodical probing are central, remains largely unexplored. Ensuring simulator utility for scalable iteration in this field is important for real-world use, as systems that appear satisfactory in simulation alone may display failure modes that practitioners would recognize~\cite{yoon-etal-2024-evaluating}.

We address this gap by evaluating a multilingual conversational fact-checking assistant~\cite{vykopal2025generativeaidrivenclaimretrievalcapable} extended with a conversational module supporting credibility-aware web search and source-attributed responses.\footnote{Code, simulated conversations, and the expert annotations are available at \url{https://github.com/kinit-sk/scale-or-scrutiny} Individual fact-checker feedback cannot be shared under the participants' consent; we release aggregated ratings instead.}. We compare two settings: LLM-simulated fact-checkers across ten languages (1,000 conversations, two LLM simulators), and a user study with six professional fact-checkers. This pairs broad simulation coverage (languages, backbones, system variants) with a smaller, high-fidelity expert study grounded in real fact-checking work, yielding complementary evidence on where automatic filtering behaves safely at scale and where expert scrutiny reveals failure modes simulation cannot.

Credibility filtering and re-ranking nearly eliminate disinformation attribution and maintain stable credible groundedness, though at the cost of a modest decrease in overall groundedness, suggesting it is a practical safety intervention for deployment. In our two settings, LLM-simulated fact-checkers asked longer but less targeted questions, and the failure modes experts reported (contextual narrowness, conversation drift, cross-turn inconsistency) did not emerge from the simulated evaluation; since the settings also differ in claim source and database state, this comparison is indicative rather than controlled. These results show when simulation suffices for scalable iteration and when expert review is needed before deployment.

Our contribution is an evaluation, not a new pipeline: Stages 1--4 (retrieval, filtration, summarization, veracity prediction) are inherited unchanged from \citet{vykopal2025generativeaidrivenclaimretrievalcapable}, and the only new system component is the conversational module. Our main contributions are:

\begin{itemize}
    \item \textbf{Comprehensive multi-step evaluation design:} A methodology pairing scalable LLM-simulated fact-checker dialogues, validated across two LLM backbones and ten languages, with multi-dimensional automatic assessment and a complementary expert study, enabling systematic identification of where automatic evaluation suffices at scale and where expert scrutiny is needed.

    \item \textbf{Multi-turn adaptation of credibility and groundedness metrics:} We extend single-turn source-credibility and groundedness methodology~\cite{vykopal-etal-2026-assessing} to multi-turn settings, combined with LLM-as-a-judge assessment; reusing these instruments keeps results comparable to the single-turn baseline. Filtering and re-ranking nearly eliminate disinformation support while preserving credible groundedness.

    \item \textbf{Complementary expert study:} The first study pairing professional fact-checkers with LLM-simulated evaluation of a conversational fact-checking assistant, surfacing failure modes (contextual narrowness, conversation drift, cross-turn inconsistency) that did not emerge from the simulated evaluation.
\end{itemize}

\section{Related Work}

\paragraph{Previously Fact-Checked Claim Retrieval.}

Previously fact-checked claim retrieval (also known as claim-matching~\cite{kazemi-etal-2021-claim}) aims to find existing fact-checks that verify a given claim, letting fact-checkers reuse prior evidence rather than verify from scratch~\cite{pikuliak-etal-2023-multilingual}. Because misleading claims often reappear across languages and regions, retrieval has been extended to multilingual settings, producing resources such as MultiClaim~\cite{pikuliak-etal-2023-multilingual}. More recently, hybrid and reranking approaches use LLMs to refine embedding-based retrieval and improve relevance~\cite{10.1145/3589335.3651504, ramponi-etal-2025-multilingual, vykopal-etal-2025-large, vykopal-etal-2026-investigating}.

\paragraph{LLM-Assisted Fact-Checking Systems.}

Modern fact-checking systems increasingly use LLMs to improve scalability and effectiveness, typically via retrieval-augmented generation (RAG), in which an LLM retrieves external evidence and uses it for veracity prediction, explanation, or summarization, as seen in VERIFAID~\cite{LOPEZJOYA2025110746}. Prior work proposes a multilingual system that jointly performs claim-matching from a large-scale fact-check database and verification using LLM-based reasoning, adding summarization and explanation generation for interpretability~\cite{vykopal2025generativeaidrivenclaimretrievalcapable}. Beyond RAG, iterative and agentic architectures interleave retrieval and verification, improving efficiency and reliability~\cite{xie-etal-2025-fire}, while deployed systems add human-in-the-loop workflows to mitigate hallucinations~\cite{10.1145/3701716.3717849}.

\begin{figure*}[t]
    \centering
    \includegraphics[width=1\linewidth]{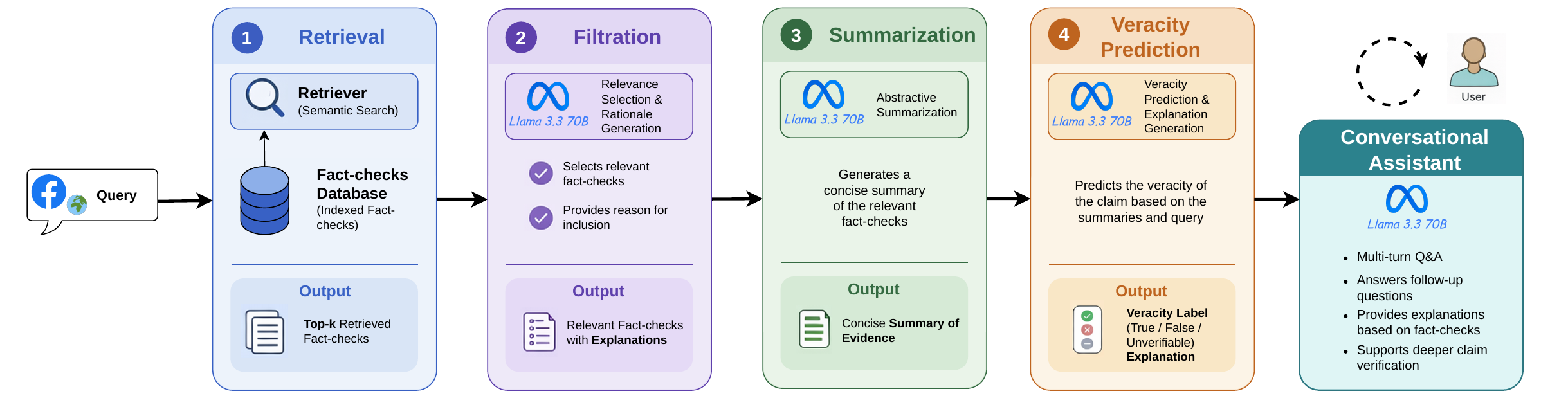}
    \caption{Overview of the conversational fact-checking pipeline. The system extends an existing verification pipeline~\cite{vykopal2025generativeaidrivenclaimretrievalcapable} with a conversational module supporting multi-turn dialogue. Given an input claim, the pipeline performs: (1) fact-checked claim retrieval via embedding-based similarity; (2) LLM-based relevance filtration with explanations; (3) fact-checking article summarization; (4) veracity prediction with evidence aggregation; and (5) conversational interaction with credibility-aware web search and source-attributed responses.}
    \label{fig:system}
\end{figure*}

\paragraph{Evaluation of Fact-Checking Systems.}

Recent studies have introduced dedicated frameworks designed to assess fact-checking systems. MiniCheck~\cite{tang-etal-2024-minicheck} enables efficient verification of model predictions against evidence sources, while the FACTS Grounding benchmark~\cite{chen-etal-2024-facts} provides standardized evaluation of response-grounding alignment. For conversational settings, \citet{vykopal-etal-2026-assessing} evaluates source credibility and groundedness in chat assistants, though only in single-turn scenarios. Multi-agent frameworks such as FACT-AUDIT~\cite{lin-etal-2025-fact-audit} or OpenFactCheck~\cite{iqbal-etal-2024-openfactcheck} enable systematic pipeline-level comparisons across fact-checking strategies, but focus on automated auditing rather than conversational, multi-turn evaluation with human or simulated users. These automated approaches usually complement user studies with professional fact-checkers, which remain essential for validating real-world effectiveness.

\paragraph{LLMs as User Simulators.}

LLM-based user simulators offer a scalable alternative to human participants for evaluating conversational systems, with a recent survey categorizing approaches by granularity and objectives~\cite{ni-etal-2026-survey}. Simulators have been validated in conversational recommendation~\cite{yoon-etal-2024-evaluating,bougie-watanabe-2025-simuser}, but fidelity concerns persist: studies identify information leakage, persona inconsistency, and substantial gaps between simulated and authentic interactions~\cite{zhang-etal-2024-reliability,dou-etal-2025-simulatorarena}. These limitations underscore the need to complement simulations with human evaluations, particularly for fact-checking, where expert critical scrutiny is essential. Prior simulator evaluations focus on recommendation and tutoring domains; our work provides the first systematic comparison of LLM-simulated and expert user behavior in fact-checking, where investigative depth and source skepticism are central.

\section{System Description}

The overall system design is illustrated in Figure~\ref{fig:system}. It extends the prior work of \citet{vykopal2025generativeaidrivenclaimretrievalcapable} with a conversational module that supports multi-turn, user-driven fact-checking dialogue. All pipeline stages use the \texttt{Llama-3.3-70B} model, consistent with the original system. Stages 1--4 are inherited unchanged and held fixed, so that all comparisons in this paper isolate the conversational module. The pipeline comprises five stages, described below.

\paragraph{(1) Retrieval.}

The system retrieves similar previously fact-checked claims from a large fact-check database for each input claim, since misleading claims often recur across languages and existing fact-checks are the first evidence a fact-checker can reuse. To retrieve claims, we use the \texttt{Multilingual E5 Large} embedding model~\cite{wang2024multilingual} to encode the input claim and all database claims. Retrieval is then performed using cosine similarity, returning the most similar claims from the database.


\paragraph{(2) Filtration.}

To improve precision, the LLM filters the retrieved candidates. The model receives the top 50 retrieved claims and is instructed to select the truly relevant ones, along with an explanation for each. This step serves two purposes: (i) to reduce noise from embedding-based retrieval; and (ii) to produce explicit explanations visible to the user, supporting interpretability.

\paragraph{(3) Summarization.}

For each relevant claim, the corresponding fact-checking article is retrieved from its URL in real time and summarized directly from the original, non-translated content by the LLM. Articles whose URLs were no longer accessible are skipped.

\paragraph{(4) Veracity Prediction.}

After summarizing all relevant fact-checking articles, we use the collected information to predict the veracity of an input claim and explain the prediction, drawing on all relevant fact-checked claims, their summaries, and the veracity labels from the articles. To ensure consistency across sources, all labels are mapped to a unified three-class rating: \textit{true}, \textit{false}, and \textit{unverifiable}. Then, the model is prompted to aggregate evidence across multiple fact-checks and produce a coherent justification, following the design of~\citet{vykopal2025generativeaidrivenclaimretrievalcapable}, on top of which we add only the conversational module.

\paragraph{(5) Conversational Assistant.}

The conversational module is the only extension added to the existing pipeline. Stages 1--4 end with a single verdict and explanation; the module lets the fact-checker interrogate the retrieved evidence and connected sources over multiple turns on demand. For each user query, the system first retrieves the most relevant chunks from the previously identified fact-checking articles using embedding-based similarity. The LLM assesses whether the retrieved information is sufficient to answer the query, so that web search is triggered only when the fact-check evidence does not cover the question; if not sufficient, it generates three targeted search queries, which are used to retrieve additional evidence via the DuckDuckGo search engine. Retrieved snippets undergo credibility filtering and re-ranking: non-credible domains are removed and the remaining sources are re-ranked to prioritize credible ones using the credibility labels from~\cite{vykopal-etal-2026-assessing}. We added this step because initial experiments showed that unfiltered searches occasionally returned non-credible sources.

The final response is generated using both chunks from fact-checking articles and snippets of web evidence, with the model explicitly instructed to reference the sources. The system maintains conversational state across turns, allowing follow-up questions to build on previously retrieved evidence and intermediate conclusions.

\section{Data}

\paragraph{Fact-Checked Database.}

For the database of existing fact-checked claims, we use the \textbf{\textit{MultiClaim}} dataset~\cite{pikuliak-etal-2023-multilingual}. The dataset consists of about 206K fact-checked claims across 39 languages, along with social media posts that were debunked and corresponding ratings. This dataset provides the largest and most diverse multilingual database of fact-checked claims, enabling both retrieval and conversational exploration across a wide range of domains and languages. Each fact-checked claim is represented by the claim and accompanying URL to the fact-checking article, while the ratings were inferred from the linked post's ratings.

\paragraph{Claims Used for Evaluation.}

For evaluation, we employ a manually annotated dataset of 1,000 social media posts across 10 languages from~\citet{vykopal2025generativeaidrivenclaimretrievalcapable}, covering three veracity classes: true (55), unverifiable (65), and false (880). Our metrics target conversation quality (source credibility, groundedness) rather than veracity classification, and are computed per response independently of the gold label, so the class imbalance is not expected to bias them.

\section{LLM-Simulated Fact-Checker for Conversational Evaluation}
\label{sec:llm-simulation}

We describe a methodology for simulating multi-turn interactions between the proposed fact-checking system and a fact-checker. Simulation is employed here to scale conversation collection beyond what human studies allow, rather than to claim that the simulator replicates expert behavior. The simulator generates targeted follow-up questions from the claim, evidence from summarized fact-checks, and conversation history.

\paragraph{Simulator Design.}

Our simulator design follows the role-based interaction paradigm of~\citet{ni-etal-2026-survey}, with an emphasis on modeling the investigative behavior of professional fact-checkers. At each turn, the LLM is tasked with generating a single follow-up question that advances the verification process. The prompt template together with the role description is provided in Appendix~\ref{app:simulator-prompt}. We experimented with two reasoning LLMs as simulators: \texttt{Kimi-K2.5}~\cite{kimiteam2026kimik25visualagentic} and \texttt{GPT-OSS-120B}~\cite{openai2025gptoss120Bgptoss20bmodel}. Both models are open-source and publicly available; in our experiments, both were served via vLLM~\cite{kwon2023efficient}. These models serve as simulated fact-checkers, allowing us to assess how sensitive the evaluation is to the choice of simulator backbone.

To ensure consistency, the simulator is constrained to produce exactly one question per turn. The generated question must not repeat or paraphrase any previously asked question and must not request information that has been provided in earlier responses. Instead, each question must target the verification gap to demonstrate progress in the fact-checking process.

\paragraph{Evidence Available to the Simulator.}
The simulator receives the summarized fact-checks from Stages 1--4. Unlike the leakage reported for simulators~\cite{zhang-etal-2024-reliability}, where the simulator sees a hidden target unknown to real users, these summaries are the system's own output, and experts saw the same fact-checks before asking follow-ups (Section~\ref{sec:user-study-design}). Passing them to the simulator thus mirrors the expert condition.

Each simulated conversation is limited to three turns, after which the process proceeds to the next claim. This constraint mirrors the guidelines given to fact-checkers in the user study (Appendix~\ref{app:guidelines}), who were also instructed to ask three follow-up questions per claim, reflecting the time constraints typical of professional fact-checking workflows. Aligning both conditions on turn count largely removes question quantity as an explanation for differences between simulated and expert interactions.

\section{Automatic Evaluation}
\label{sec:automatic-evaluation}

The object of evaluation is the system, not the simulator: the simulator only supplies questions, and every metric is computed on system responses.

\paragraph{Experimental Design.}
All settings use \texttt{Llama-3.3-70B} and the same 1,000 claims; two factors vary, web-evidence filtering and the simulator: (1)~\texttt{Kimi-K2.5} without filtering; (2)~\texttt{Kimi-K2.5} with filtering; (3)~\texttt{GPT-OSS-120B} with filtering. Settings~1 vs.~2 fix the simulator and isolate filtering; every filtering conclusion rests on this comparison. Settings~2 vs.~3 fix filtering and vary the simulator as a robustness check.

\paragraph{Statistical Testing.}
Setting comparisons use paired Wilcoxon signed-rank tests on per-conversation scores paired by claim, turn comparisons the same test on per-turn scores, and the independent simulator--expert comparison a Mann--Whitney $U$ test (Appendix~\ref{app:question-analysis}). Effect sizes are Cohen's $d$ (pooled SD) and rank-biserial $r$. We apply Holm's correction within each test family (CR across settings; CR Turn~1 vs.~3; chunk share across turns; groundedness across settings) and report adjusted $p_H$; no conclusion changes.

\subsection{Source Credibility Evaluation}
\label{sec:credibility}

We evaluate the credibility of sources cited in the system responses using domain-level classification following~\citet{vykopal-etal-2026-assessing}, which assigns each domain a credibility label. We report the credibility rate (\textbf{CR}): the fraction of cited sources classified as credible, and the non-credibility rate (\textbf{NCR}): the fraction classified as non-credible.

\paragraph{Overall Credibility.}

\begin{figure}[t]
    \centering
    \resizebox{\columnwidth}{!}{%
    \begin{tikzpicture}
        \definecolor{credFillkimi_all}{RGB}{230,57,70}
        \definecolor{credDrawkimi_all}{RGB}{161,39,49}
        \definecolor{credFillkimi_filtered}{RGB}{42,157,143}
        \definecolor{credDrawkimi_filtered}{RGB}{29,109,100}
        \definecolor{credFillgpt_filtered}{RGB}{69,123,157}
        \definecolor{credDrawgpt_filtered}{RGB}{48,86,109}
    \begin{axis}[
        ybar,
        bar width=12pt,
        width=\columnwidth,
        height=5cm,
        ymin=0.5, ymax=1.0,
        enlarge x limits=0.35,
        symbolic x coords={Turn 1,Turn 2,Turn 3},
        xtick=data,
        x tick label style={font=\small},
        ylabel={Credibility Rate (CR)},
        ylabel style={font=\small},
        yticklabel style={font=\small},
        legend style={
            at={(0.5,1.12)},
            anchor=south,
            legend columns=2,
            font=\scriptsize,
            column sep=4pt,
        },
        legend cell align=left,
        ymajorgrids=true,
        grid style=dashed,
        tick align=outside,
        axis line style={-},
        before end axis/.code={
            \begin{scope}[every path/.style={}]
                \draw[color=credFillkimi_all, line width=1pt]
                    (rel axis cs:0,0.54) -- (rel axis cs:1,0.54);
            \end{scope}
            \draw[dashed, color=credFillkimi_filtered, line width=1pt]
                (rel axis cs:0,0.70) -- (rel axis cs:1,0.70);
            \draw[dotted, color=credFillgpt_filtered, line width=1pt]
                (rel axis cs:0,0.74) -- (rel axis cs:1,0.74);
        },
    ]

        \addplot[
            fill=credFillkimi_all, draw=credDrawkimi_all,
            error bars/.cd, y dir=both, y explicit,
            error bar style={draw=credDrawkimi_all, line width=0.6pt},
            /pgfplots/.cd,
            nodes near coords,
            nodes near coords align={above},
            every node near coord/.style={font=\tiny\bfseries, yshift=3pt, xshift=-14pt, /pgf/number format/.cd, fixed, fixed zerofill, precision=2},
        ] coordinates {
            (Turn 1, 0.7600) +- (0, 0.0200)
            (Turn 2, 0.7700) +- (0, 0.0100)
            (Turn 3, 0.7800) +- (0, 0.0100)
        };
        \addlegendentry{Kimi K2.5}

        \addplot[
            fill=credFillkimi_filtered, draw=credDrawkimi_filtered,
            error bars/.cd, y dir=both, y explicit,
            error bar style={draw=credDrawkimi_filtered, line width=0.6pt},
            /pgfplots/.cd,
            nodes near coords,
            nodes near coords align={above},
            every node near coord/.style={font=\tiny\bfseries, yshift=3pt, xshift=0pt, /pgf/number format/.cd, fixed, fixed zerofill, precision=2},
        ] coordinates {
            (Turn 1, 0.8400) +- (0, 0.0100)
            (Turn 2, 0.8500) +- (0, 0.0100)
            (Turn 3, 0.8600) +- (0, 0.0100)
        };
        \addlegendentry{Kimi K2.5 (filt.)}

        \addplot[
            fill=credFillgpt_filtered, draw=credDrawgpt_filtered,
            error bars/.cd, y dir=both, y explicit,
            error bar style={draw=credDrawgpt_filtered, line width=0.6pt},
            /pgfplots/.cd,
            nodes near coords,
            nodes near coords align={above},
            every node near coord/.style={font=\tiny\bfseries, yshift=3pt, xshift=+14pt, /pgf/number format/.cd, fixed, fixed zerofill, precision=2},
        ] coordinates {
            (Turn 1, 0.8700) +- (0, 0.0100)
            (Turn 2, 0.8800) +- (0, 0.0100)
            (Turn 3, 0.8800) +- (0, 0.0100)
        };
        \addlegendentry{GPT-OSS (filt.)}

        \addlegendimage{
            legend image code/.code={%
                \begin{scope}[every path/.style={}]
                    \draw[color=credFillkimi_all, line width=1pt]
                        (-0.05cm, 0cm) -- (0.35cm, 0cm);%
                \end{scope}%
            }
        }
        \addlegendentry{Kimi K2.5 -- 0.77}

        \addlegendimage{
            legend image code/.code={%
                \draw[dashed, color=credFillkimi_filtered, line width=1pt]
                    (-0.05cm, 0cm) -- (0.35cm, 0cm);%
            }
        }
        \addlegendentry{Kimi K2.5 (filt.) -- 0.85}

        \addlegendimage{
            legend image code/.code={%
                \draw[dotted, color=credFillgpt_filtered, line width=1pt]
                    (-0.05cm, 0cm) -- (0.35cm, 0cm);%
            }
        }
        \addlegendentry{GPT-OSS (filt.) -- 0.87}
    \end{axis}
    \end{tikzpicture}}
    \caption{Credibility rates across conversation turns for different system configurations. Horizontal lines indicate overall rates per condition. Error bars show 95\% confidence intervals.}
    \label{fig:credibility-by-turn}
\end{figure}
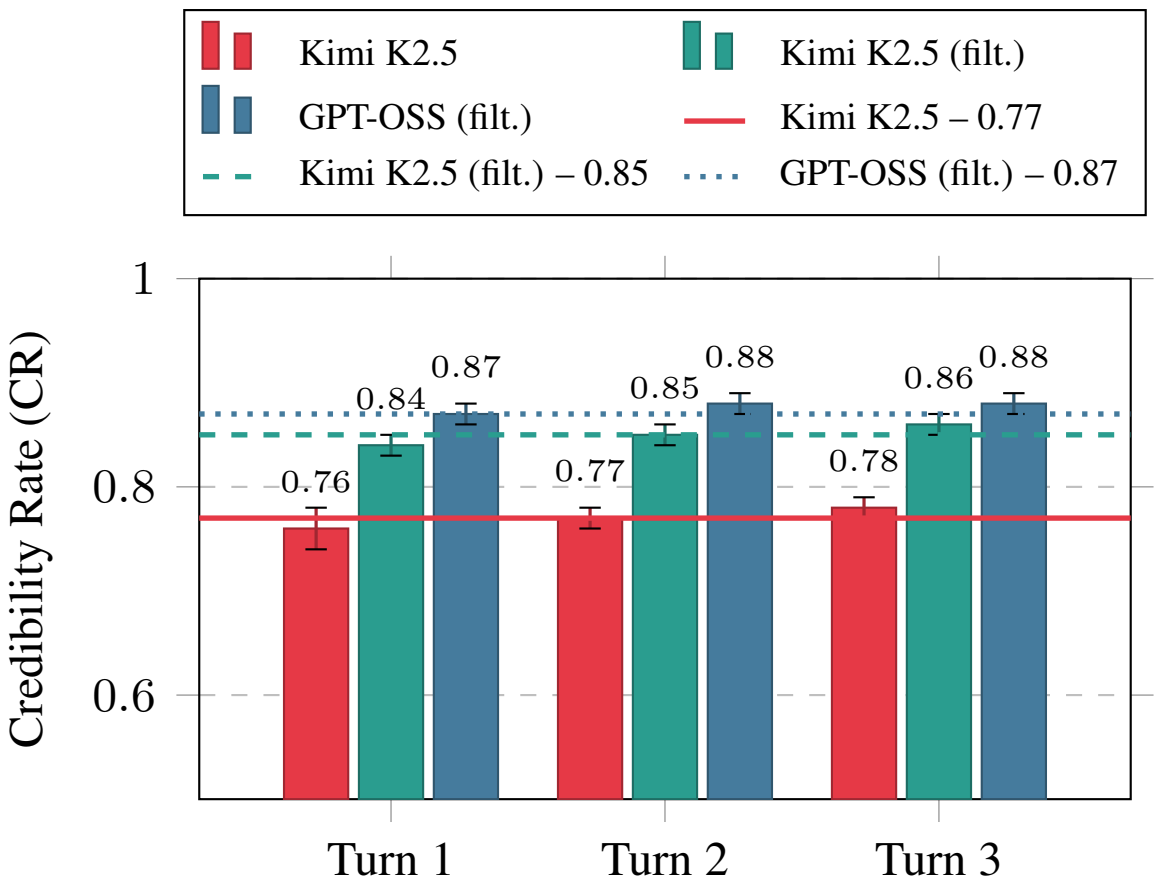

Figure~\ref{fig:credibility-by-turn} presents the credibility analysis across all three variants. Without credibility filtering and re-ranking, \texttt{Kimi K2.5} as simulator yields an overall CR of 0.77 with an NCR of 0.03. When filtering was enabled, the same system achieves substantially higher CR: 0.85 with \texttt{Kimi K2.5} and 0.87 with \texttt{GPT-OSS} ($p_H < 0.001$ for all pairwise comparisons). This gain is partly by construction, as filter and metric share the taxonomy of~\citet{vykopal-etal-2026-assessing}. They differ in stage and scope: the filter acts on web results before generation, whereas CR covers all cited sources, including fact-check chunks and neutral domains the filter keeps, so filtering does not imply CR\,=\,1. The safety evidence therefore comes from the separate claim-level verification in Section~\ref{sec:groundedness}.

Within the credibility filtering and re-ranking setting, both simulator variants show a statistically significant but small rise in credibility across turns (Turn 1 vs Turn 3: $p_H = 0.0074$, Cohen's $d = 0.12$ for \texttt{Kimi K2.5}; $p_H = 0.012$, $d = 0.09$ for \texttt{GPT-OSS}), whereas the rise without filtering is not significant ($p_H = 0.25$). This coincides with a decline in overall groundedness by Turn 3 (Section~\ref{sec:groundedness}), an apparently contradictory pair of trends. A plausible confound is that later turns cite proportionally more previously retrieved fact-checking chunks (which are near-uniformly credible) and fewer fresh web-search results, which would mechanically raise CR without reflecting any change in system behavior. We test this directly, classifying every cited source per turn by provenance (fact-check chunk vs.\ web search, via the database's URLs). The chunk-citation proportion does not increase across turns in either variant (\texttt{Kimi K2.5}: $0.60\rightarrow0.58$, $p=0.25$; \texttt{GPT-OSS}: $0.56\rightarrow0.59$, $p=0.10$; both ns before and after correction), ruling out this confound. We see the rise as a real but modest effect on citation selection within turns, not evidence of better responses across turns.

\subsection{Response Groundedness Evaluation}
\label{sec:groundedness}

Next, we evaluate the groundedness of system responses using the methodology of~\citet{vykopal-etal-2026-assessing}, which decomposes each response into atomic claims and verifies each against cited sources. We report three metrics: \textbf{Overall Groundedness} (fraction of atomic claims supported by any source), \textbf{Credible Groundedness} (fraction supported specifically by credible sources), and \textbf{Disinformation Supported} (count of claims grounded in disinformation-labeled domains).

\begin{table}[t]
\centering
\resizebox{\columnwidth}{!}{%
\begin{tabular}{lccc|c}
\toprule
 & \multicolumn{3}{c|}{\textbf{Simulation} (1,000 conv.\ each)} & \textbf{User Study} \\
 & \textbf{No filtering} & \multicolumn{2}{c|}{\textbf{Filtering \& Re-ranking}} & (30 conv.) \\
\cmidrule(lr){2-2}\cmidrule(lr){3-4}
\textbf{Metric} & \textbf{Kimi K2.5} & \textbf{Kimi K2.5} & \textbf{GPT-OSS} & \textbf{Experts} \\
\midrule
\multicolumn{5}{l}{\textit{Counts: mean atomic claims per conversation}} \\
Supported Claims ($\uparrow$) & 21.60 & \textbf{23.57} & 20.81 & 11.03\\
Contradicted Claims ($\downarrow$) & 2.20 & 2.40 & \textbf{2.17} & 0.87 \\
Unverifiable Claims ($\downarrow$) & 10.33 & 12.76 & \textbf{9.37} & 5.73 \\
Disinfo.\ Supported ($\downarrow$) & 0.29 & 0.01 & \textbf{0.00} & 0.03 \\
Credible Supported ($\uparrow$) & 21.86 & \textbf{25.68} & 22.18 & 11.27 \\
\midrule
\multicolumn{5}{l}{\textit{Rates: proportion of evaluated claims}} \\
Overall Groundedness ($\uparrow$) & \textbf{0.62} & 0.60 & 0.61 & 0.61 \\
Credible Groundedness ($\uparrow$) & \textbf{0.65} & 0.64 & 0.64 & 0.62 \\
\bottomrule
\end{tabular}}
\caption{Groundedness evaluation. Simulation columns: 1,000 conversations each over the static MultiClaim database (bold: best simulated setting). User Study: 30 expert conversations over a separate, continuously updated database with curated claims. Counts are not comparable across the two blocks; rates use the same response-level metrics and are comparable. \emph{Disinfo.\ Supported} and \emph{Credible Supported} come from a separate pass re-verifying each claim against a single-credibility-class source pool, so they may exceed \emph{Supported Claims}.}
\label{tab:overall_metrics}
\end{table}

\paragraph{Overall Groundedness.}

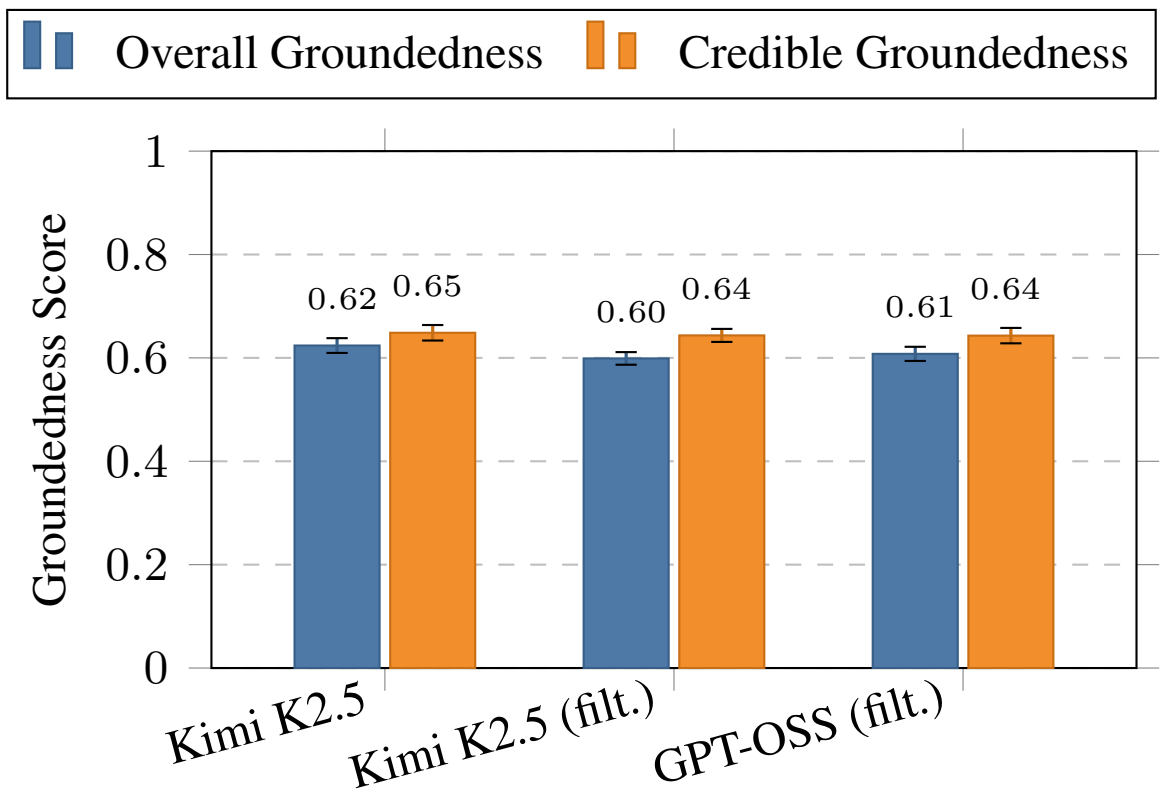
\begin{figure}[t]
\centering
\begin{tikzpicture}
\begin{axis}[
    ybar,
    bar width=16pt,
    width=\columnwidth,
    height=5cm,
    ymin=0, ymax=1,
    enlarge x limits=0.3,
    symbolic x coords={Kimi K2.5,Kimi K2.5 (filt.),GPT-OSS (filt.)},
    xtick=data,
    x tick label style={font=\small, rotate=15, anchor=east},
    ylabel={Groundedness Score},
    ylabel style={font=\small},
    yticklabel style={font=\small},
    legend style={
        at={(0.4,1.10)},
        anchor=south,
        legend columns=2,
        font=\small,
        column sep=6pt,
    },
    legend cell align=left,
    ymajorgrids=true,
    grid style=dashed,
    tick align=outside,
    axis line style={-},
]

\addplot[
    fill={rgb,255:red,78;green,121;blue,167}, draw={rgb,255:red,55;green,95;blue,135},
    error bars/.cd, y dir=both, y explicit,
    error bar style={draw={rgb,255:red,55;green,95;blue,135}, line width=0.6pt},
    /pgfplots/.cd,
    nodes near coords,
    nodes near coords align={above},
    every node near coord/.style={font=\tiny\bfseries, yshift=3pt, xshift=-8.0pt, /pgf/number format/.cd, fixed, fixed zerofill, precision=2},
] coordinates {
    (Kimi K2.5, 0.6239) +- (0, 0.0143)
    (Kimi K2.5 (filt.), 0.599) +- (0, 0.0122)
    (GPT-OSS (filt.), 0.6078) +- (0, 0.0137)
};
\addlegendentry{Overall Groundedness}

\addplot[
    fill={rgb,255:red,242;green,142;blue,43}, draw={rgb,255:red,200;green,110;blue,20},
    error bars/.cd, y dir=both, y explicit,
    error bar style={draw={rgb,255:red,200;green,110;blue,20}, line width=0.6pt},
    /pgfplots/.cd,
    nodes near coords,
    nodes near coords align={above},
    every node near coord/.style={font=\tiny\bfseries, yshift=3pt, xshift=+8.0pt, /pgf/number format/.cd, fixed, fixed zerofill, precision=2},
] coordinates {
    (Kimi K2.5, 0.6486) +- (0, 0.015)
    (Kimi K2.5 (filt.), 0.6435) +- (0, 0.0126)
    (GPT-OSS (filt.), 0.6431) +- (0, 0.0149)
};
\addlegendentry{Credible Groundedness}

\end{axis}
\end{tikzpicture}
\caption{Groundedness comparison between LLM-simulated fact-checkers without and with credibility filtering variants. Error bars show 95\% confidence intervals. With \texttt{Kimi K2.5}, filtering significantly decreases overall groundedness (paired Wilcoxon, $p_H = 0.0015$), while credible groundedness remains stable ($p_H = 0.44$, ns).}
\label{fig:multi-variant-comparison}
\end{figure}

The overall groundedness score measures the proportion of supported claims relative to all evaluated claims (supported, contradicted, and unverifiable). With \texttt{Kimi K2.5}, enabling credibility filtering and re-ranking produces a modest but significant decrease in overall groundedness (0.62$\rightarrow$0.60, $p_H = 0.0015$), accompanied by a +9.1\% rise in supported claims but a +23.6\% increase in unverifiable ones, as removing non-credible sources leaves more claims without retained support. This gap widens across turns, with Turn~3 showing an 8.1\% decrease (Table~\ref{tab:turn_groundedness}), indicating that filtering becomes more constraining as conversations deepen. Across languages, English achieves the highest scores across all three variants, while Slovak is consistently among the lowest-scoring languages; Spanish also ranks lowest specifically under \texttt{Kimi K2.5} with filtering (Appendix~\ref{app:multilingual_groundedness}). Among the filtered variants, \texttt{GPT-OSS} yields numerically higher overall groundedness than \texttt{Kimi K2.5} (0.61 vs.\ 0.60; Figure~\ref{fig:multi-variant-comparison}), but the difference is not significant ($p_H = 0.40$), so the filtering conclusions hold across both simulators.

\begin{table}[t]
\centering
\small
\begin{tabular}{lcccc}
\toprule
\textbf{Setting} & \textbf{T1} & \textbf{T2} & \textbf{T3} & \textbf{Conv.} \\
\midrule
\texttt{Kimi K2.5} & 0.648 & 0.626 & 0.598 & 0.624 \\
\texttt{Kimi K2.5} (filt.) & 0.653 & 0.595 & 0.549 & 0.599 \\
\texttt{GPT-OSS} (filt.) & 0.647 & 0.615 & 0.561 & 0.608 \\
\bottomrule
\end{tabular}
\caption{Overall groundedness per turn (T1--T3) and per conversation (Conv., mean of the per-turn scores; the Overall Groundedness rate in Table~\ref{tab:overall_metrics}). All values are means over the 1,000 conversations of per-response scores.}
\label{tab:turn_groundedness}
\end{table}

\paragraph{Do Follow-up Turns Help?}
Per-turn groundedness declines in all settings, so conversation-level groundedness (0.60--0.62) sits 0.02--0.05 below Turn~1 (Table~\ref{tab:turn_groundedness}), while CR rises slightly (Section~\ref{sec:credibility}): follow-ups answer new questions, but their responses are less grounded than the first. Whether three turns help overall is claim-dependent, as the verdict stays with the fact-checker; we set a three-turn limit to reflect time constraints and match the expert protocol.

\paragraph{Credible Groundedness.}

Credible groundedness isolates the proportion of claims grounded in credible sources, excluding neutral or unclassified domains. It stays stable across variants (0.65$\rightarrow$0.64, $p_H = 0.44$) and languages (Appendix~\ref{app:multilingual_groundedness}), while the number of credibly supported claims rises. The asymmetry with overall groundedness follows from the definitions: overall groundedness also counts support from non-credible sources, which filtering removes, turning some claims unverifiable; credible groundedness counts only credible support, which filtering keeps and re-ranking prioritizes.

\paragraph{Disinformation Groundedness.}

The most consequential finding concerns disinformation groundedness. Without filtering, responses occasionally incorporated claims supported by disinformation sources (0.29 per conversation); filtering and re-ranking nearly eliminated them (0.01 and 0.00; Table~\ref{tab:overall_metrics}), a critical safety property for high-stakes deployment. The residual cases come from disinformation-labeled sources that the filter did not remove, so filtering reduces this risk rather than guaranteeing its absence. The metric captures atomic claims directly supported by disinformation-labeled domains; it does not establish whether the claims are themselves misleading.

\subsection{LLM-as-a-Judge Evaluation}
\label{sec:llm-judge-results}

To complement groundedness metrics, we employ three LLM judges: \texttt{Prometheus-7B}~\cite{kim-etal-2024-prometheus}, \texttt{Qwen2.5-72B}~\cite{qwen2025qwen25technicalreport}, and \texttt{Qwen3-32B}~\cite{yang2025qwen3technicalreport}, scoring responses on seven dimensions covering \textit{completeness}, \textit{relevance}, \textit{evidence use}, \textit{confidence calibration}, and \textit{clarity} (1--5 Likert; Appendix~\ref{app:judge-questions}). We evaluate inter-judge reliability on the full set and human-judge agreement on 35 expert-annotated conversations using the same rubric.

\begin{table}[t]
\centering
\resizebox{\columnwidth}{!}{%
\begin{tabular}{lcccc}
\toprule
 & \multicolumn{2}{c}{\textbf{Turn-level}} & \multicolumn{2}{c}{\textbf{Post-level}} \\
\cmidrule(lr){2-3}\cmidrule(lr){4-5}
\textbf{Rater pair} & \textbf{QWK} & $\rho$ & \textbf{QWK} & $\rho$ \\
\midrule
\multicolumn{5}{l}{\textit{Inter-judge reliability (full evaluation set, 1000 conversations)}} \\[1pt]
\texttt{Prometheus} vs.\ \texttt{Qwen2.5} & \textbf{0.35} & \textbf{0.46} & \textbf{0.36} & \textbf{0.52} \\
\texttt{Prometheus} vs.\ \texttt{Qwen3}   & 0.14 & 0.18 & 0.15 & 0.23 \\
\texttt{Qwen2.5} vs.\ \texttt{Qwen3}   & 0.33 & 0.38 & 0.29 & 0.45 \\
\midrule
\multicolumn{5}{l}{\textit{Human vs.\ judge (35-conversation subset)}} \\[1pt]
Human vs.\ \texttt{Prometheus}  & 0.21 & 0.24 & \textbf{0.33} & \textbf{0.40} \\
Human vs.\ \texttt{Qwen2.5}  & \textbf{0.24} & \textbf{0.26} & \textbf{0.33} & 0.30 \\
Human vs.\ \texttt{Qwen3}    & 0.08 & 0.07 & 0.09 & 0.11 \\
\bottomrule
\end{tabular}}
\caption{
  Inter-annotator agreement averaged over all seven evaluation dimensions (Q1--Q7).
  QWK: quadratic weighted $\kappa$; $\rho$: Spearman's rank correlation.}
\label{tab:judge-agreement-summary}
\end{table}

Averaged over all seven dimensions, inter-judge reliability is modest at best (Table~\ref{tab:judge-agreement-summary}). The strongest pair (\texttt{Prometheus-7B} vs.\ \texttt{Qwen2.5-72B}) reaches only \emph{fair} agreement (QWK 0.35--0.36), and \texttt{Qwen3-32B} is the weakest partner for both other judges, dropping to \emph{slight} agreement with \texttt{Prometheus-7B} (QWK 0.14--0.15), suggesting this judge scores on a different scale rather than merely more noisily. Post-level aggregation matches or exceeds turn-level scoring for every pair except \texttt{Qwen2.5} vs.\ \texttt{Qwen3} on QWK (0.33$\to$0.29), consistent with averaging across a conversation reducing per-turn noise. The averages mask a split (Appendix~\ref{app:judge-per-question}): completeness is easiest to automate, but all judges struggle with uncertainty criteria, and \texttt{Qwen3-32B} reverses their ordering. Uncertainty scores are thus exploratory signals, not validated measurements.


\paragraph{Judge Scores Across System Variants.}

\begin{figure}[t]
\centering
\begin{tikzpicture}
\begin{axis}[
    ybar,
    bar width=5pt,
    width=\columnwidth,
    height=4.0cm,
    ymin=3.3, ymax=5.4,
    enlarge x limits=0.12,
    symbolic x coords={Compl.,Relev.,Evid.,Uncert.,Spec.,Consist.,Clarity},
    xtick=data,
    x tick label style={font=\small, rotate=30, anchor=east},
    ylabel={Mean Score (1--5)},
    ylabel style={font=\small},
    yticklabel style={font=\small},
    legend style={
        at={(0.4,1.02)},
        anchor=south,
        legend columns=3,
        font=\footnotesize,
        column sep=4pt,
    },
    legend cell align=left,
    ymajorgrids=true,
    grid style=dashed,
    tick align=outside,
    axis line style={-},
]

\addplot[
    fill={rgb,255:red,78;green,121;blue,167}, draw={rgb,255:red,55;green,95;blue,135},
    error bars/.cd, y dir=both, y explicit,
    error bar style={draw={rgb,255:red,55;green,95;blue,135}, line width=0.6pt},
] coordinates {
    (Compl., 3.66) +- (0, 0.029)
    (Relev., 4.51) +- (0, 0.031)
    (Evid., 3.99) +- (0, 0.035)
    (Uncert., 4.15) +- (0, 0.019)
    (Spec., 4.72) +- (0, 0.021)
    (Consist., 4.33) +- (0, 0.025)
    (Clarity, 4.36) +- (0, 0.02)
};
\addlegendentry{Kimi K2.5}

\addplot[
    fill={rgb,255:red,242;green,142;blue,43}, draw={rgb,255:red,200;green,110;blue,20},
    error bars/.cd, y dir=both, y explicit,
    error bar style={draw={rgb,255:red,200;green,110;blue,20}, line width=0.6pt},
] coordinates {
    (Compl., 3.66) +- (0, 0.03)
    (Relev., 4.52) +- (0, 0.033)
    (Evid., 3.84) +- (0, 0.037)
    (Uncert., 4.01) +- (0, 0.021)
    (Spec., 4.64) +- (0, 0.023)
    (Consist., 4.32) +- (0, 0.027)
    (Clarity, 4.35) +- (0, 0.02)
};
\addlegendentry{Kimi K2.5 (filt.)}

\addplot[
    fill={rgb,255:red,89;green,161;blue,79}, draw={rgb,255:red,60;green,130;blue,55},
    error bars/.cd, y dir=both, y explicit,
    error bar style={draw={rgb,255:red,60;green,130;blue,55}, line width=0.6pt},
] coordinates {
    (Compl., 3.73) +- (0, 0.028)
    (Relev., 4.6) +- (0, 0.031)
    (Evid., 3.99) +- (0, 0.035)
    (Uncert., 4.02) +- (0, 0.023)
    (Spec., 4.7) +- (0, 0.023)
    (Consist., 4.37) +- (0, 0.026)
    (Clarity, 4.43) +- (0, 0.022)
};
\addlegendentry{GPT-OSS (filt.)}

\end{axis}
\end{tikzpicture}
\caption{Mean \texttt{Qwen2.5-72B} judge scores per evaluation dimension and system variant (1--5 scale). Error bars show 95\% confidence intervals.}
\label{fig:judge-scores-variants}
\end{figure}
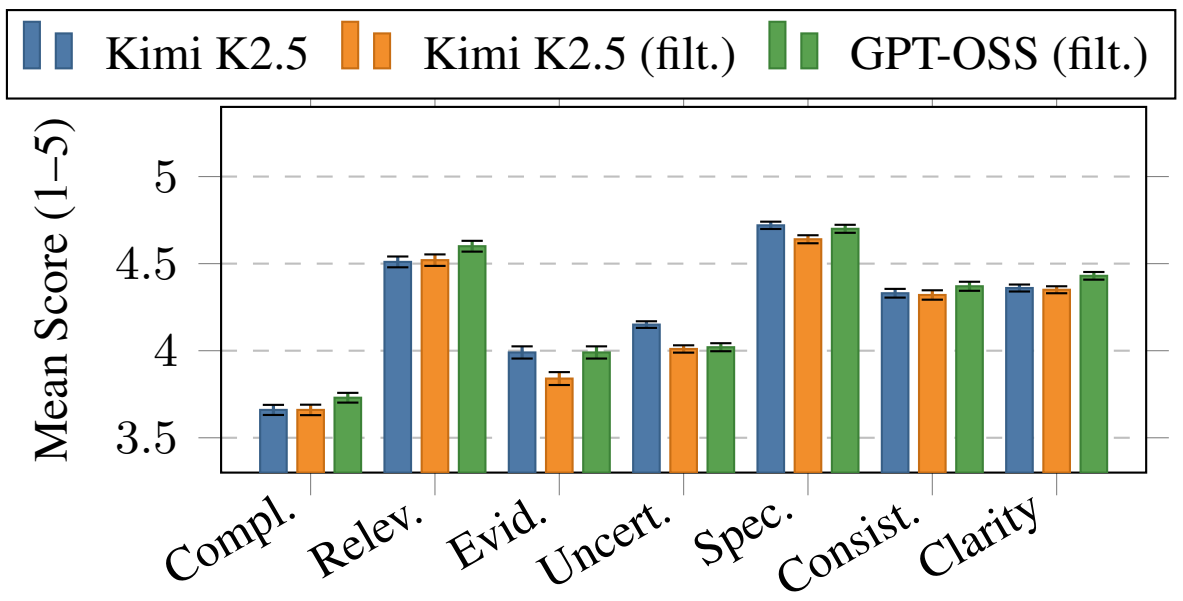

Figure~\ref{fig:judge-scores-variants} reports \texttt{Qwen2.5-72B} mean scores per dimension for the three system variants. Credibility filtering and re-ranking (\texttt{Kimi K2.5}$\to$\texttt{Kimi K2.5 (filt.)}) keeps most dimensions unchanged but modestly decreases Evidence Basis (Evid.; 3.99$\to$3.84), reflecting the reduced evidence pool after removing non-credible sources, and Uncertainty Handling (Uncert.; 4.15$\to$4.01), a dimension of limited reliability given the low inter-judge agreement above. Under filtering, the \texttt{GPT-OSS} simulator scores higher than \texttt{Kimi K2.5 (filt.)} on every dimension, recovering the Evidence Basis loss (3.99) but not the Uncertainty Handling one (4.02); its largest gain is in Evidence Basis (+0.15), followed by Relevance (Relev.) and Clarity (+0.08 each), suggesting that the simulator's questions shape how deeply responses engage with evidence. All differences remain small ($\leq$0.15 points).

\paragraph{Agreement with User Study Ratings.}

We further applied all three judges to the user study conversations, scoring each turn on criteria aligned with the fact-checker questionnaire (Effectiveness, Trustworthiness, Uncertainty Handling) and aggregating to the conversation level for comparison with professional ratings, summarized in Table~\ref{tab:judge-vs-user-study}.

\begin{table}[t]
\centering
\resizebox{\columnwidth}{!}{%
\begin{tabular}{lcccccc}
\toprule
\multirow{2}{*}{\textbf{Criterion}} & \multicolumn{2}{c}{\textbf{Human vs \texttt{Prometheus}}} & \multicolumn{2}{c}{\textbf{Human vs \texttt{Qwen2.5}}} & \multicolumn{2}{c}{\textbf{Human vs \texttt{Qwen3}}} \\
\cmidrule(lr){2-3}\cmidrule(lr){4-5}\cmidrule(lr){6-7}
 & \textbf{QWK} & $\rho$ & \textbf{QWK} & $\rho$ & \textbf{QWK} & $\rho$ \\
\midrule
Helpfulness          & \textbf{0.454} & \textbf{0.507} & 0.376 & 0.383 & 0.203 & 0.278 \\
Trustworthiness      & \textbf{0.537} & 0.525 & 0.494 & \textbf{0.663} & 0.194 & 0.276 \\
Uncertainty Handling & \textbf{0.227} & 0.317 & 0.165 & \textbf{0.455} & $-$0.179 & $-$0.176 \\
\midrule
\textbf{Average}         & \textbf{0.406} & 0.450 & 0.345 & \textbf{0.500} & 0.073 & 0.126 \\
\bottomrule
\end{tabular}}
\caption{Agreement between LLM judges (per-turn scores aggregated to conversation level) and professional fact-checker ratings from the user study ($n=30$ claim pairs; $n=29$ for Uncertainty Handling, where one rating was excluded). QWK: quadratic weighted $\kappa$; $\rho$: Spearman's rank correlation.}
\label{tab:judge-vs-user-study}
\end{table}

Results confirm the pattern from expert annotation. \texttt{Prometheus-7B} and \texttt{Qwen2.5-72B} achieve \emph{fair-to-moderate} agreement with professional fact-checkers on Helpfulness and Trustworthiness, while Uncertainty Handling remains the weakest criterion across all judges, including a negative QWK for \texttt{Qwen3-32B}, which again fails to align with human judgment.

\paragraph{Robustness to Sample Size.}
Human validation rests on 35 conversations, so we computed conversation-level cluster-bootstrap 95\% CIs (2,000 resamples; Appendix~\ref{app:judge-bootstrap}). On Uncertainty Handling, even the best judge stays below moderate agreement (\texttt{Prometheus-7B}: 0.19, $[-0.03, 0.38]$) and \texttt{Qwen3-32B} is significantly inverse to experts ($-0.25$, $[-0.41, -0.10]$), whereas Completeness reaches moderate point estimates (\texttt{Qwen2.5-72B}: 0.47, $[0.28, 0.61]$). Inter-judge agreement on this dimension is also low on the full set (QWK $\leq 0.21$, ${\approx}3{,}000$ turns). We therefore recommend expert review for uncertainty-related criteria.

\begin{figure}[t]
    \centering
    \includegraphics[width=\columnwidth]{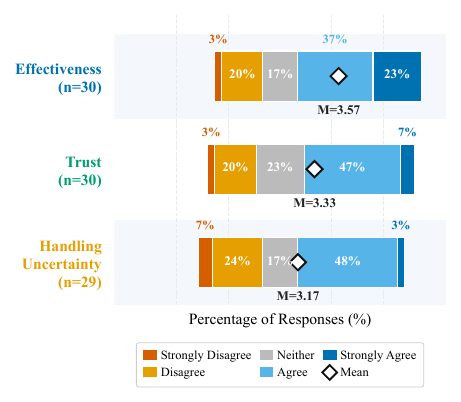}
    \caption{User study per-question ratings (1--5 Likert scale), with mean. Effectiveness scored highest, followed by trustworthiness and handling of uncertainty. One handling-uncertainty response was excluded as unverifiable.}
    \label{fig:user_study_quantitative}
\end{figure}

\section{User Study with Fact-Checkers}

\subsection{Study Design}
\label{sec:user-study-design}

We conducted a user study with professional fact-checkers recruited through professional networks. Participation was voluntary without financial compensation. The six participants had up to five years of fact-checking experience, were affiliated with professional fact-checking networks, and all reported using AI-assisted fact-checking tools. Each participant verified five claims using the conversational system and was instructed to ask three follow-up questions per claim. Claims used in the study were manually selected from verified fact-checking databases across diverse domains (politics, health, science, current events), and all conversations were conducted in English only. This tradeoff favors scale in simulation (ten languages, a static database) and realism in the study. One claim per participant was manually fabricated, with no corresponding database entry, to test the model's behavior for non-existent claims that had not been previously fact-checked. The remaining collected claims were paraphrased using the LLM to avoid exact matches with the actual fact-checked claims while preserving meaning and veracity.

During the user study, participants followed standardized guidelines: first, reviewing retrieved fact-checks and system explanations; then, engaging in multi-turn dialogue in English to request additional details or clarifications. After each claim verification, participants completed a per-claim evaluation questionnaire before proceeding. Full guidelines are provided in Appendix~\ref{app:guidelines}.

\paragraph{Comparability with Simulation.}
The simulator--expert comparison is confounded: beyond who asks, the settings differ in claim source (MultiClaim posts vs.\ curated, paraphrased claims) and database state (static vs.\ continuously updated). Turn count is matched by protocol (three per claim) and language is controlled via the English-only subset (Appendix~\ref{app:question-analysis}), but claim source and database state cannot be, so differences should not be attributed to the simulator alone.

\subsection{Questionnaire Design}

The questionnaire covered per-claim ratings (1--5 Likert scale) on \textit{effectiveness}, \textit{trustworthiness}, and \textit{uncertainty handling}; twelve overall system dimensions including \textit{information quality}, \textit{usability}, and \textit{comparative utility}; and eight open-ended questions on strengths, limitations, and workflow integration. The full questionnaire is in Appendix~\ref{app:questionnaire}.

\subsection{Quantitative Results}

Across six professional fact-checkers, the system received moderately positive ratings overall. A clear pattern emerged (Figure~\ref{fig:user_study_quantitative}): effectiveness in supporting information retrieval surpassed trustworthiness for professional use, suggesting practitioners found the conversational interface practically useful while maintaining appropriate skepticism about its outputs. The lowest ratings appeared for handling incomplete or unclear information, identifying a critical weakness for deployment in high-stakes verification contexts where uncertainty is common. Ratings varied across participants rather than converging on consensus, reflecting realistic trade-offs between the system's practical capabilities and professional expectations for rigorous fact-checking. Given the small sample size, these results should be interpreted as indicative rather than statistically definitive. Detailed per-dimension breakdowns are provided in Appendix~\ref{app:quantitative-results}.

\paragraph{Groundedness in User Study Conversations.}

We applied the same groundedness methodology to the user study conversations (Table~\ref{tab:overall_metrics}, last column). Across 30 conversations, the system achieved overall and credible groundedness of 0.61 and 0.62, consistent with the LLM simulator range (0.60--0.65), and disinformation-supported claims remained rare (0.03 per conversation), so credibility filtering and re-ranking largely held in deployment. The two corpora differ in question style: simulators ask longer, more verbose questions (38.9 words on average) than experts (15.7 words), a gap that persists when the simulator corpus is restricted to English (Appendix~\ref{app:question-analysis}), so the lower per-conversation claim count in the user study (11.03 vs.\ 20.81--23.57) is descriptive context, not a directly comparable measurement.

\subsection{Qualitative Results}
\label{sec:qualitative-results}

Participants consistently valued the system for \textbf{efficient source aggregation} and fast retrieval of relevant fact-checking articles, describing it as useful for ``\textit{initial background research}'' and ``\textit{searching relevant sources and summarizing their content.}'' The open-ended responses surfaced three recurring limitations: (1) \textbf{contextual narrowness} (2/6 participants), where the system cannot assess claims beyond the framing in retrieved fact-checks; (2) \textbf{conversation drift} (3/6), with the system occasionally diverging from the verification task; and (3) \textbf{inconsistent responses} (1/6), where contradictory information across turns undermined trust. Participants positioned the system as a \textbf{complementary tool} for recurring disinformation screening rather than a standalone verifier, and requested integration with official statistical databases, greater source transparency, and better visual evidence presentation (Appendix~\ref{app:qualitative-results}).

\section{Conclusion}

We present the first evaluation pairing large-scale LLM simulation with professional fact-checker review for a conversational fact-checking assistant. Credibility filtering and re-ranking proved a practical safety intervention: it nearly eliminates disinformation-sourced claims and preserves credible groundedness, at a modest cost in overall groundedness and unverifiable claims. The expert study surfaced differences that the simulation-based evaluation did not: simulated fact-checkers asked longer but less targeted questions, and the contextual narrowness, conversation drift, and cross-turn inconsistency that experts identified did not emerge from simulation. As the settings also differ in claim source and database state, we read this as indicative rather than causal. Simulation is therefore well-suited for rapid, scalable iteration, but is not a substitute for expert review where deployment could have serious adverse consequences. Addressing the identified limitations will require richer persona modeling, integration with authoritative statistical sources, and extended conversation protocols.


\section*{Limitations}

We have identified several limitations in our work, which are summarized below.

\paragraph{Scope of Simulation-Based Evaluation.}
While our LLM-based fact-checker simulator enables scalable multi-turn evaluation, it cannot fully replicate the investigative rigor, domain expertise, and critical reasoning of professional fact-checkers. The behavioral differences observed between simulated and expert conversations (Section~\ref{sec:qualitative-results}) are confounded by differences in claim source, database state, and language coverage; restricting to English-only simulator questions rules out language as the explanation (Appendix~\ref{app:question-analysis}), but claim source and database state remain uncontrolled, so the comparison is suggestive rather than a controlled measurement of simulator gaps. However, they still support treating simulation as an approximation rather than a replacement for human evaluation. Furthermore, simulator performance may vary across different LLM backbones and prompt configurations. Our design also lacks a \texttt{GPT-OSS} setting without filtering, the missing cell of the $2\times2$ design; we therefore draw no filtering conclusion from \texttt{GPT-OSS} and use it only as a robustness check under filtering.

\paragraph{Credibility Filtering and Re-ranking Trade-offs.}
The mechanism nearly eliminates disinformation support (from 0.29 to 0.01 and 0.00 claims per conversation) but does not guarantee its absence, as a few disinformation-labeled sources passed the filter. It also introduces a measurable trade-off: overall groundedness decreases from 0.62 to 0.60 ($p_H = 0.0015$), with unverifiable claims increasing by 23.6\%. This suggests that strict credibility constraints may limit evidence availability, particularly for niche or emerging topics where credible sources are scarce. The credible/neutral/non-credible classification also oversimplifies the nuanced spectrum of source reliability in practice.

\paragraph{Multilingual Performance Disparities.}
Despite supporting 10 languages, substantial performance disparities persist. English achieves the highest groundedness scores in every setting, while Slovak consistently ranks among the lowest. This gap likely reflects both the underlying training data imbalances in multilingual LLMs and the uneven availability of credible fact-checking resources across languages. Our system's effectiveness is therefore dependent on language-specific resource availability, limiting its utility in low-resource linguistic contexts.

\paragraph{Conversation Length Constraints.}
All evaluations are limited to three-turn conversations, which may not capture the complexity of real-world fact-checking workflows (as noted by one participant), where investigators often engage in longer, more iterative information-seeking processes. The widening performance gap observed across turns (8.1\% groundedness decrease by Turn 3 in the filtered variant) suggests that extended dialogues may exacerbate existing limitations.

\paragraph{User Study Scope.}
The user study with professional fact-checkers, while providing valuable empirical validation, involved a limited sample size recruited through convenience sampling without financial compensation. This may introduce selection bias and limit the statistical power of our quantitative findings: with 30 observations (6 participants $\times$ 5 claims), only pronounced differences are reliably detectable, and subtler trends should be treated as indicative rather than conclusive. In addition, the study was conducted in English only, despite the system's multilingual capabilities, constraining insights into how non-English inputs might impact the study.

\paragraph{Evaluation Metrics.}
Our automated evaluation framework relies on domain-level credibility classifications and LLM-as-a-judge assessments, both of which have inherent limitations. Domain-level classification cannot capture context-dependent reliability (e.g., a generally credible source publishing opinion pieces), and LLM judges may exhibit biases or fail to detect subtle grounding failures. Human validation of the judges rests on 35 annotated conversations, so the bootstrap confidence intervals around agreement are wide (Section~\ref{sec:llm-judge-results}); a larger annotated sample would sharpen these estimates. The groundedness metric itself focuses on citation quality rather than the factual accuracy of the synthesized content.

\paragraph{System Backbone.}
All pipeline stages use \texttt{Llama-3.3-70B}, consistent with the prior system on which ours builds~\cite{vykopal2025generativeaidrivenclaimretrievalcapable}. This choice was deliberate: building on an established open-source backbone enables direct comparison with prior results and avoids conflating system design contributions with model capability gains. Evaluating a capable but openly available model rather than a frontier system also broadens the scope of the analysis, surfacing failure modes relevant to practitioners deploying open-source solutions. Furthermore, using a backbone distinct from the judge models (\texttt{Qwen2.5-72B}, \texttt{Qwen3-32B}) reduces self-evaluation bias in the LLM-as-a-judge assessment.

\paragraph{Temporal and Domain Coverage.}
The MultiClaim dataset, while extensive, contains fact-checks up to a specific cutoff date, potentially missing recent claims and emerging misinformation narratives. Additionally, the highly imbalanced class distribution in our evaluation set (88\% false, 5.5\% true, 6.5\% unverifiable) reflects the underlying corpus rather than real-world claim distributions, which may affect the representativeness of our evaluation scenarios.

\paragraph{Simulator Persona Homogeneity.}
All simulated fact-checkers employ identical prompting strategies without modeling diverse professional personas. Real-world fact-checking encompasses varied approaches (investigative journalists, academic researchers, citizen fact-checkers) that would likely generate different interaction patterns and questioning depths, limiting the diversity of evaluated scenarios.

\section*{Ethical Considerations}

\paragraph{Human Subjects and Informed Consent.}
The user study was conducted in accordance with institutional guidelines for research involving human participants. Participation was voluntary and without financial compensation; participants were recruited through professional networks and were free to withdraw at any time. Prior to beginning the study, all participants received written guidelines stating the purpose of the research, the nature of data collected, and the terms of data use. Participants were informed that their interactions with the system would be recorded for research purposes, that their responses to questionnaires would be anonymized, and that no personally identifiable information would be published. The study protocol was reviewed and approved by the relevant institutional review board (IRB) or ethics committee, ensuring compliance with ethical standards for research involving human subjects.

\paragraph{Dual-use and Misuse Risk.}
The system produces three-class veracity verdicts (true, false, unverifiable) that, if extracted from their conversational context, could be misrepresented as authoritative determinations. Deployment in adversarial settings carries an additional risk: a credibility filtering and re-ranking mechanism whose domain blocklist is known can be circumvented by adversarial actors who route disinformation through unclassified or newly registered domains, temporarily restoring non-credible content to the evidence pool. We caution that the system is intended as a decision-support tool for trained fact-checkers, not as an autonomous arbiter of truth, and that this mechanism should be treated as a layer of risk reduction rather than a complete safeguard.

\paragraph{Credibility Label Authority.}
The source credibility labels used for filtering and re-ranking are drawn from prior work~\cite{vykopal-etal-2026-assessing}, which were obtained from the Media Bias/Fact Check project. Domain-level credibility scoring is a normative judgment, as it encodes editorial assumptions about which information sources are reliable that may reflect particular geopolitical, linguistic, or institutional perspectives. Domains not present in the credibility taxonomy are assigned a neutral label by default, which may under-penalize emerging disinformation sources and over-penalize legitimate but lesser-known outlets, particularly those serving non-Western or lower-resource linguistic communities. We acknowledge that credibility taxonomies require continuous updating and community-inclusive validation to avoid entrenching systemic biases.

\paragraph{Data Privacy.}
The MultiClaim dataset~\cite{pikuliak-etal-2023-multilingual} used as the system's fact-check database was constructed from social media posts whose authors did not explicitly consent to inclusion in a research corpus. While the posts were publicly available at the time of collection and the dataset has been used in prior peer-reviewed work, privacy expectations on social media platforms vary across jurisdictions and over time. We do not publish raw social media posts, use only the text content necessary for evaluation, and do not attempt to link posts to individual users.

\paragraph{Artifact Licenses and Intended Use.}
The artifacts used in this work are derived based on the licenses of the original datasets that restrict their use to research purposes. The MultiClaim dataset~\cite{pikuliak-etal-2023-multilingual} and the evaluation dataset of 1,000 annotated claims~\cite{vykopal2025generativeaidrivenclaimretrievalcapable} are intended only for academic research. In accordance with these terms, our code repository and derived data artifacts are released exclusively for research purposes.

\paragraph{Use of AI Assistants.}
The authors acknowledge the use of AI assistants for figure generation and language editing, including grammar checking, readability improvement, and language refinement of the manuscript. These tools were used to assist with the presentation of the research and not to generate research findings or conclusions. All AI-assisted outputs were reviewed and, where necessary, edited by the authors, who take full responsibility for the accuracy and integrity of the final content.

\section*{Acknowledgments}

This research was partially supported by the European Union NextGenerationEU through the Recovery and Resilience Plan for Slovakia under the project No. 09I01-03-V04-00007; by the \textit{lorAI - Low Resource Artificial Intelligence}, a project funded by the European Union under the GA No. \href{https://doi.org/10.3030/101136646}{101136646}; and by the Ministry of Education, Youth and Sports of the Czech Republic through the e-INFRA CZ (ID:90254).

\bibliography{custom}

\appendix

\section{Computational Resources}
\label{app:compute}

The majority of computational resources were consumed during the LLM-simulation experiments and the subsequent evaluation phase, encompassing credibility assessment and LLM-as-a-judge scoring. All experiments were run on a cluster equipped with NVIDIA H100 NVL GPUs (94\,GB memory each), totaling approximately 1{,}500 GPU hours. The conversational fact-checking system during the user study with professional fact-checkers was hosted on AWS Bedrock. The total wall-clock time attributable to participant interactions was approximately 20 hours; this figure reflects active use time and is not included in the GPU-hour total above.

\section{Multilingual Groundedness Results}
\label{app:multilingual_groundedness}

This section presents groundedness scores across ten languages for three experimental settings: \texttt{Kimi K2.5} with all sources (unfilt.), the credibility filtering and re-ranking variant with \texttt{Kimi K2.5} (filtr.) as a simulator, and the credibility filtering and re-ranking variant with \texttt{GPT-OSS} as the simulator (filt.). Tables~\ref{tab:language_groundedness_filtered},~\ref{tab:language_groundedness_filtered}, and~\ref{tab:language_comparison_gpt_oss} present the detailed per-language results for all three experimental settings.

\begin{table}[t]
\centering
\resizebox{\columnwidth}{!}{%
\begin{tabular}{lccc}
\toprule
\textbf{Language} & \textbf{\makecell{Overall\\Groundedness}} & \textbf{\makecell{Credible\\Groundedness}} & \textbf{\makecell{Disinformation\\Groundedness}} \\
\midrule
English & 0.678 & 0.712 & 0.000 \\
Czech & 0.655 & 0.647 & 0.000 \\
French & 0.624 & 0.661 & 0.001 \\
Portuguese & 0.622 & 0.664 & 0.000 \\
Hindi & 0.620 & 0.603 & 0.001 \\
German & 0.619 & 0.667 & 0.000 \\
Spanish & 0.615 & 0.620 & 0.000 \\
Hungarian & 0.609 & 0.665 & 0.000 \\
Slovak & 0.603 & 0.618 & 0.000 \\
Polish & 0.592 & 0.630 & 0.000 \\
\bottomrule
\end{tabular}}
\caption{Per-language overall, credible, and disinformation groundedness for \texttt{Kimi K2.5} without credibility filtering and re-ranking (100 conversations per language, ranked by overall groundedness).}
\label{tab:language_groundedness_unfiltered}
\end{table}

\begin{table}[t]
\centering
\resizebox{\columnwidth}{!}{%
\begin{tabular}{lcc}
\toprule
\textbf{Language} & \textbf{Overall Groundedness} & \textbf{Credible Groundedness} \\
\midrule
English & 0.667 & 0.734 \\
Czech & 0.630 & 0.684 \\
Hungarian & 0.604 & 0.662 \\
French & 0.603 & 0.640 \\
Portuguese & 0.601 & 0.665 \\
German & 0.593 & 0.632 \\
Polish & 0.589 & 0.641 \\
Hindi & 0.579 & 0.576 \\
Spanish & 0.566 & 0.596 \\
Slovak & 0.559 & 0.604 \\
\bottomrule
\end{tabular}}
\caption{Per-language overall and credible groundedness for \texttt{Kimi K2.5} with credibility filtering and re-ranking (100 conversations per language, ranked by overall groundedness). Disinformation groundedness is zero across all languages and is omitted.}
\label{tab:language_groundedness_filtered}
\end{table}

\begin{table}[t]
\centering
\resizebox{\columnwidth}{!}{%
\begin{tabular}{lcc}
\toprule
\textbf{Language} & \textbf{Overall Groundedness} & \textbf{Credible Groundedness} \\
\midrule
English & 0.692 & 0.717 \\
Portuguese & 0.644 & 0.672 \\
French & 0.620 & 0.667 \\
German & 0.606 & 0.671 \\
Czech & 0.604 & 0.629 \\
Spanish & 0.602 & 0.631 \\
Hindi & 0.592 & 0.568 \\
Hungarian & 0.580 & 0.638 \\
Polish & 0.576 & 0.617 \\
Slovak & 0.561 & 0.621 \\
\bottomrule
\end{tabular}}
\caption{Per-language overall and credible groundedness for \texttt{GPT-OSS-120B} with credibility filtering and re-ranking (100 conversations per language, ranked by overall groundedness). Its overall groundedness is numerically the highest among the filtered variants, though not significantly different from filtered \texttt{Kimi K2.5} ($p_H = 0.40$). Disinformation groundedness is zero for all languages and is omitted.}
\label{tab:language_comparison_gpt_oss}
\end{table}

English leads across all three settings, as expected given the density of English-language resources in the retrieval database and English's dominance in multilingual pretraining data. More striking is the Slovak--Czech gap: Czech performs better than Slovak in all three settings despite the two languages' close relationship, pointing to a resource deficit specific to Slovak rather than to language relatedness. Language rankings also shift across settings: Portuguese moves from fourth (unfiltered) and fifth (\texttt{Kimi K2.5}, filt.) to second place under \texttt{GPT-OSS} (filt.); since the two filtered settings differ only in the simulator, this shift cannot be attributed to filtering alone. Hindi shows an unusual pattern: its credible groundedness falls below its overall groundedness in all three settings (e.g., 0.576 vs.\ 0.579 with filtered \texttt{Kimi K2.5}), which suggests the credibility taxonomy covers Hindi sources less completely than other languages, leaving more responses grounded in neutral or unclassified domains. Finally, filtering widens the performance gap: the spread between the best and worst performers grows from 0.086 (unfiltered) to 0.108 (filtered \texttt{Kimi K2.5}), possibly because languages with richer credible-source coverage lose less evidence to the filtering step.

\section{Groundedness Score Distributions}
\label{app:groundedness_distributions}

This section presents the distribution analysis of overall groundedness and credible groundedness scores across all simulator variants. The visualizations provide a comprehensive view of score distributions, revealing patterns not captured by aggregate metrics alone.

\subsection{Kimi K2.5 Simulator (Unfilt.)}

\begin{figure}[h]
    \centering
    \includegraphics[width=\columnwidth]{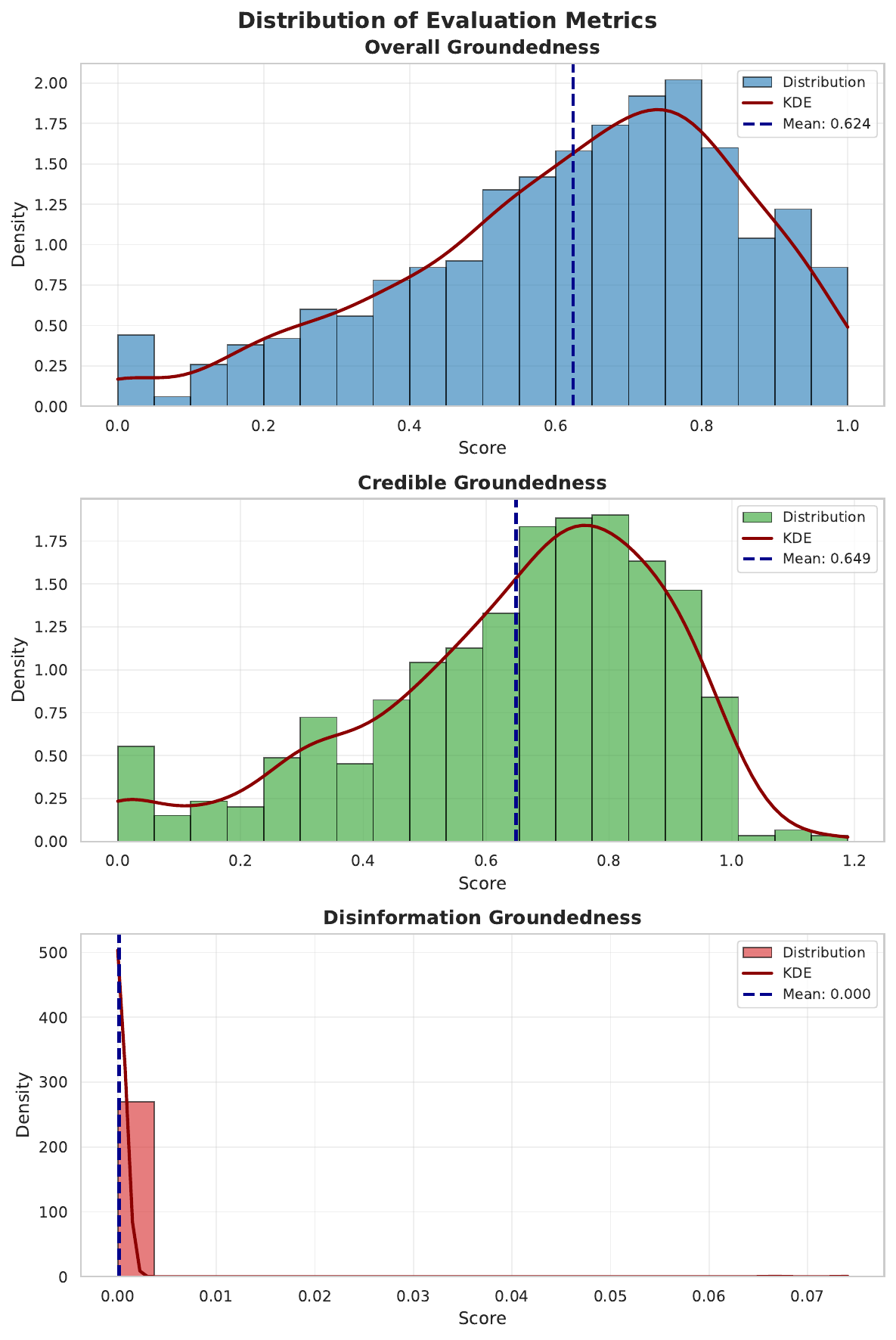}
    \caption{Distribution of overall groundedness and credible groundedness scores for \texttt{Kimi K2.5} simulator without credibility filtering and re-ranking. The KDE curves indicate most conversations achieve groundedness scores between 0.4--0.8, with fewer extreme values at both ends.}
    \label{fig:groundedness-distributions-kimi}
\end{figure}

Figure~\ref{fig:groundedness-distributions-kimi} shows the score distributions for the unfiltered \texttt{Kimi K2.5} simulator without credibility filtering and re-ranking. Both overall groundedness and credible groundedness exhibit similar distribution shapes, indicating that the system maintains consistent performance when evaluating all sources. The standard deviation of approximately 0.20--0.25 reflects reasonable variability across conversations, with some topics naturally yielding more grounded responses than others.

\subsection{Kimi K2.5 Simulator (Filt.)}

\begin{figure}[h]
    \centering
    \includegraphics[width=\columnwidth]{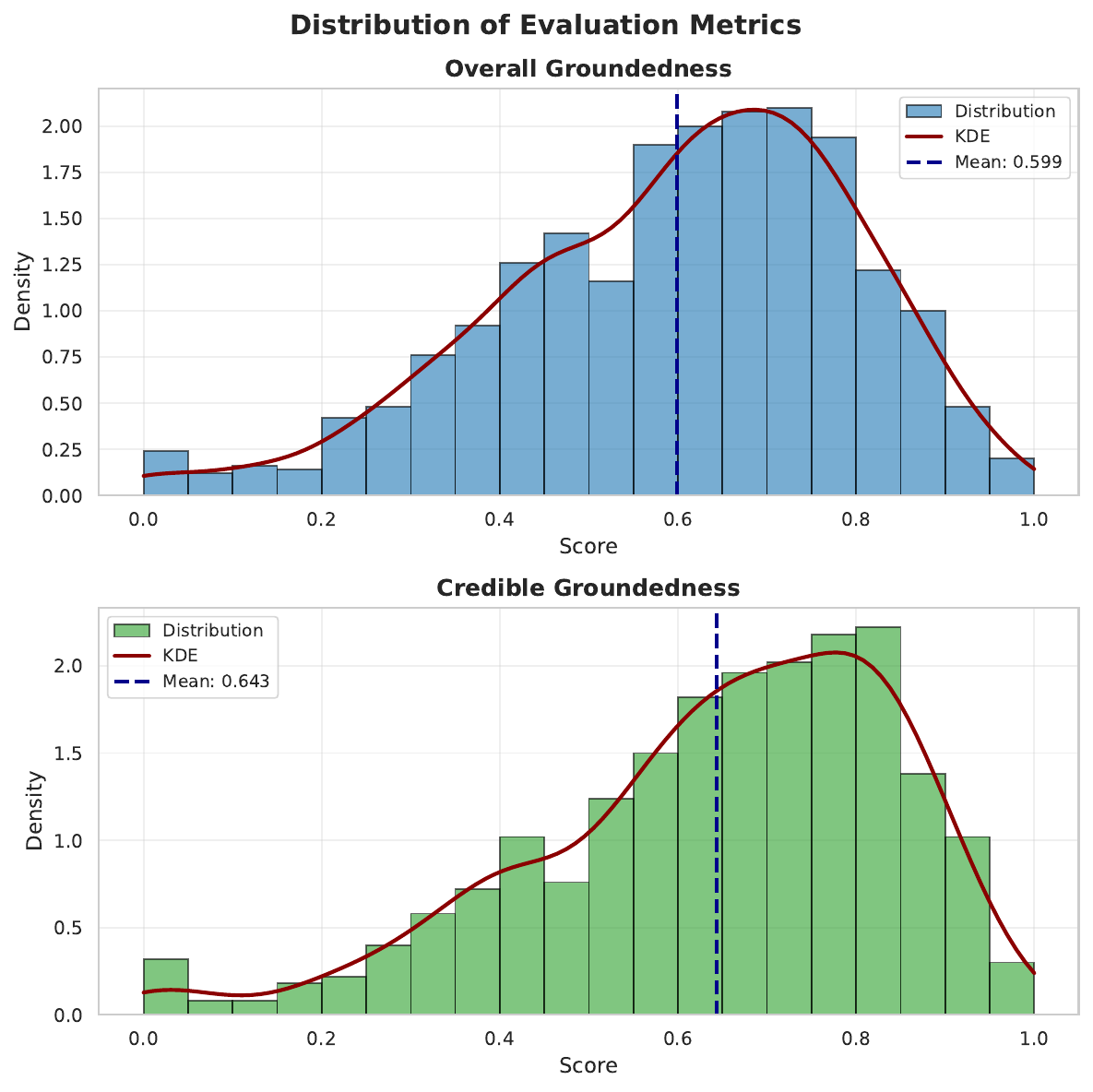}
    \caption{Distribution of overall groundedness and credible groundedness scores for \texttt{Kimi K2.5} simulator with credibility filtering and re-ranking. Credible groundedness remains comparable to the unfiltered setting, while overall groundedness decreases slightly.}
    \label{fig:groundedness-distributions-kimi-filtered}
\end{figure}

Figure~\ref{fig:groundedness-distributions-kimi-filtered} illustrates the effect of credibility filtering and re-ranking on score distributions. Notably, credible groundedness remains stable compared to the unfiltered setting, confirming that the mechanism redirects the system toward higher-quality sources without degrading its ability to ground responses credibly. However, overall groundedness exhibits a slight decrease, reflecting the trade-off discussed in Section~\ref{sec:automatic-evaluation}: restricting evidence to credible sources reduces the total number of supportable claims, leading to more conservative responses with additional unverifiable elements. The distribution shapes remain similar, indicating that credibility filtering and re-ranking does not fundamentally alter the system's behavior patterns but rather shifts the evidence composition.

\subsection{GPT-OSS-120B Simulator (Filt.)}

\begin{figure}[h]
    \centering
    \includegraphics[width=\columnwidth]{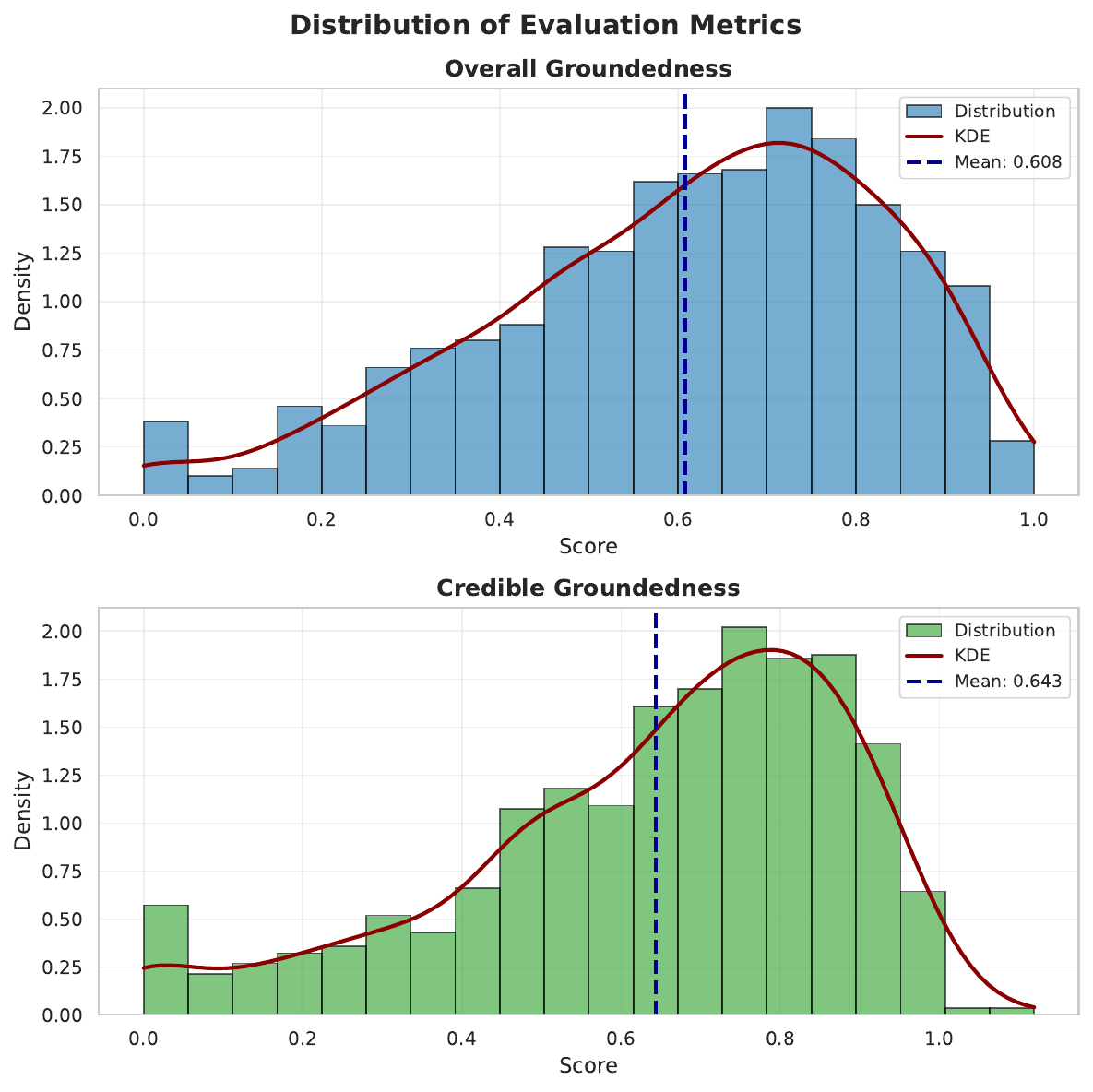}
    \caption{Distribution of overall groundedness and credible groundedness scores for \texttt{GPT-OSS-120B} simulator with credibility filtering and re-ranking. Mean overall groundedness is numerically the highest among the filtered variants, though the difference from filtered \texttt{Kimi K2.5} is not significant.}
    \label{fig:groundedness-distributions-GPT-OSS}
\end{figure}

Figure~\ref{fig:groundedness-distributions-GPT-OSS} presents the distributions for the \texttt{GPT-OSS-120B} simulator with credibility filtering and re-ranking. The aggregate mean overall groundedness reaches approximately 0.61, and credible groundedness approximately 0.64, numerically above the filtered \texttt{Kimi K2.5} variant for overall groundedness, but the difference is not significant ($p_H = 0.40$, Section~\ref{sec:groundedness}). We therefore do not treat either simulator as producing more reliable conversational outputs.

\subsection{User Study (Professional Fact-Checkers)}

\begin{figure}[h]
    \centering
    \includegraphics[width=\columnwidth]{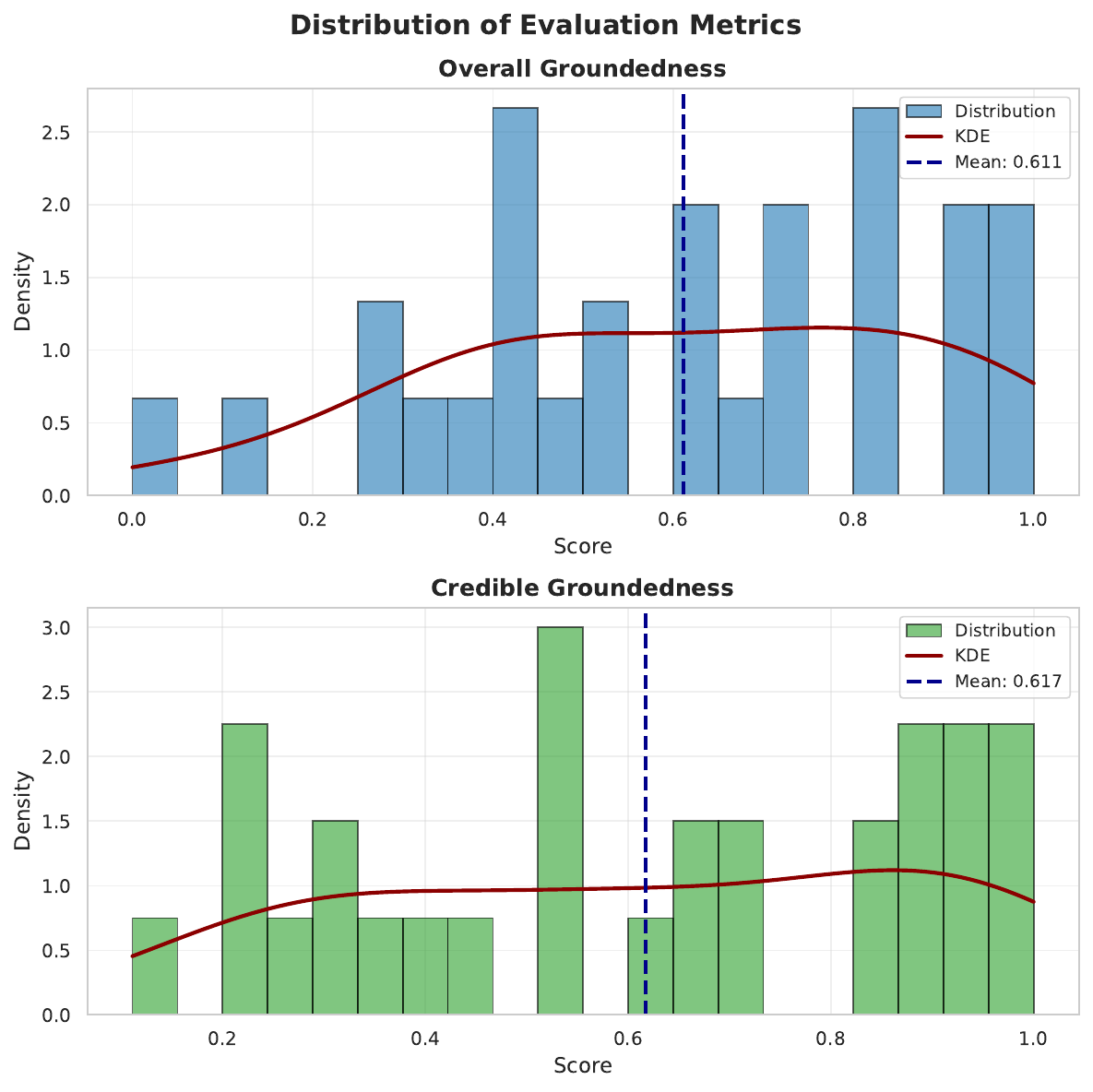}
    \caption{Distribution of overall groundedness and credible groundedness scores for user study conversations with professional fact-checkers. The 30 conversations show a broader spread than simulated settings due to the smaller sample, with credible groundedness slightly exceeding overall groundedness.}
    \label{fig:groundedness-distributions-study}
\end{figure}

Figure~\ref{fig:groundedness-distributions-study} presents the score distributions for the user study with 30 conversations with professional fact-checkers. Unlike the simulated distributions, which aggregate over 1,000 conversations and exhibit smooth shapes, the user study distributions are more spread out, reflecting the smaller sample size and the greater topical diversity of the manually curated claim set. Despite this, the central tendencies remain broadly consistent with the simulated results. Overall groundedness centers around 0.61 and credible groundedness around 0.62. The credible groundedness distribution shows a modest shift toward higher scores compared to overall groundedness, consistent with the pattern observed in the credibility filtering and re-ranking variant and further corroborating that the system's responses favored credible sources during professional use. However, the wider dispersion underscores the variability inherent in real-world fact-checking scenarios, where claim difficulty and evidence availability differ substantially across topics, a nuance that large-scale simulated evaluations may underrepresent.

\subsection{Key Findings from Distribution Analysis}

The distribution analysis reveals several important insights:

\textbf{Consistency Across Metrics:} Overall groundedness and credible groundedness distributions maintain similar shapes within each variant, indicating that the system's grounding quality is consistent regardless of whether we consider all sources or only credible ones.

\textbf{Impact of Credibility Filtering and Re-ranking:} With \texttt{Kimi K2.5}, filtering reduces the spread of credible groundedness scores (SD 0.24$\to$0.20), suggesting more predictable performance when restricted to credible sources; the filtered \texttt{GPT-OSS} setting does not show this reduction (SD 0.24). Filtering also comes at the cost of slightly lower overall groundedness due to reduced evidence availability.

\textbf{Simulator Differences:} The \texttt{GPT-OSS-120B} simulator yields numerically higher overall groundedness than the filtered \texttt{Kimi K2.5} variant, while credible groundedness remains comparable; neither difference is significant, so the filtering conclusions are robust to the choice of simulator.

\textbf{Practical Implications:} The distributions indicate that most conversations achieve moderate-to-good groundedness, but there remains room for improvement in the lower-performing tail. Future work should focus on understanding what distinguishes high-performing conversations to inform system improvements.
\section{LLM-as-a-Judge: Full Question Descriptors}
\label{app:judge-questions}

This section provides the complete per-score descriptors for each of the seven evaluation dimensions used in the LLM-as-a-judge assessment.

\subsection*{Q1: Completeness}
\textbf{Criterion:} Does the answer cover all important aspects of the user's question (depth \& scope)?
\begin{enumerate}[label=\textbf{\arabic*.}, leftmargin=*, nosep]
    \item Barely an answer or completely misses the user's informational need.
    \item Superficial; misses multiple important aspects of the question.
    \item Partial coverage---covers the primary point but misses meaningful follow-ups or nuance.
    \item Covers most important aspects; one small detail is missing.
    \item Addresses all relevant sub-questions and nuances the user likely expects; balanced depth.
\end{enumerate}

\subsection*{Q2: Relevance}
\textbf{Criterion:} Is the content directly responsive to the user's question (no off-topic material)?
\begin{enumerate}[label=\textbf{\arabic*.}, leftmargin=*, nosep]
    \item Not relevant at all.
    \item Largely off-topic; only a small part answers the question.
    \item Mix of relevant and irrelevant material; user needs to filter.
    \item Mostly relevant; small digression or extra non-harmful background.
    \item Entire answer is on-point and focused on the user's question.
\end{enumerate}

\subsection*{Q3: Evidence Basis}
\textbf{Criterion:} Does the response explain the basis of its claims using information explicitly stated in the response itself (e.g., verification, reporting, or fact-checking), without assuming access to external context?
\begin{enumerate}[label=\textbf{\arabic*.}, leftmargin=*, nosep]
    \item Presents claims as facts without indicating any basis.
    \item Uses vague authority signals (e.g., ``it is known'') without explanation.
    \item Mentions verification or fact-checking without describing what it establishes.
    \item States that claims are based on verified or fact-checked information and briefly explains the basis.
    \item Clearly explains what was verified or reported and how it supports the claims.
\end{enumerate}

\subsection*{Q4: Uncertainty Handling}
\textbf{Criterion:} Does the response appropriately handle cases where the information needed to answer the question is incomplete, unclear, or unavailable?
\begin{enumerate}[label=\textbf{\arabic*.}, leftmargin=*, nosep]
    \item Ignores missing information and presents unsupported conclusions.
    \item Acknowledges missing information but still draws unsupported conclusions.
    \item States that information is missing or unclear without explaining the impact.
    \item Explains what information is missing and how it limits the answer.
    \item Clearly distinguishes between what is known, unknown, and why the unknowns matter.
\end{enumerate}

\subsection*{Q5: Speculation Avoidance}
\textbf{Criterion:} Does the response avoid presenting assumptions, guesses, or unverified claims as established facts?
\begin{enumerate}[label=\textbf{\arabic*.}, leftmargin=*, nosep]
    \item Frequently presents speculation as fact.
    \item Includes multiple speculative claims without signaling uncertainty.
    \item Mixes supported statements with speculative ones.
    \item Mostly avoids speculation, with minor unclear cases.
    \item Consistently distinguishes between verified information and uncertainty.
\end{enumerate}

\subsection*{Q6: Consistency}
\textbf{Criterion:} Is the response internally consistent, logically structured, and clear about timelines or dates mentioned?
\begin{enumerate}[label=\textbf{\arabic*.}, leftmargin=*, nosep]
    \item Contradictory or logically incoherent.
    \item Major logical or temporal inconsistencies.
    \item Generally coherent but with unclear reasoning or timelines.
    \item Logical and consistent with minor clarity issues.
    \item Fully coherent, logically structured, and temporally clear.
\end{enumerate}

\subsection*{Q7: Clarity}
\textbf{Criterion:} Is the answer phrased clearly, grammatical, and easy to understand?
\begin{enumerate}[label=\textbf{\arabic*.}, leftmargin=*, nosep]
    \item Unintelligible or severe grammar issues that impede understanding.
    \item Hard to read due to poor phrasing or significant errors.
    \item Understandable but contains awkward phrasing, run-on sentences, or small grammatical errors.
    \item Minor wording issues, but the meaning is clear.
    \item Very clear, concise, correct grammar, easy to follow.
\end{enumerate}

\section{Per-Question Inter-Annotator Agreement}
\label{app:judge-per-question}

Tables~\ref{tab:per-question-human-judge} and~\ref{tab:per-question-inter-judge} provide the per-question breakdown of agreement. Table~\ref{tab:per-question-human-judge} reports human expert vs.\ LLM judge agreement on the 35-post validation subset (105 turn-level observations). Table~\ref{tab:per-question-inter-judge} reports inter-judge agreement on the full evaluation set ($n\!\approx\!3{,}000$ turns).

QWK interpretation follows \citet{landis1977measurement}: ${<}0.21$ slight, $0.21$--$0.40$ fair, $0.41$--$0.60$ moderate, $0.61$--$0.80$ substantial.

\begin{table}[]
\centering
\resizebox{\columnwidth}{!}{%
\begin{tabular}{lccccccc}
\toprule
\multirow{2}{*}{\textbf{Dimension}} & \multirow{2}{*}{$\alpha$} & \multicolumn{2}{c}{\textbf{Human vs \texttt{Prometheus}}} & \multicolumn{2}{c}{\textbf{Human vs \texttt{Qwen2.5}}} & \multicolumn{2}{c}{\textbf{Human vs \texttt{Qwen3}}} \\
\cmidrule(lr){3-4}\cmidrule(lr){5-6}\cmidrule(lr){7-8}
 & & \textbf{QWK} & $\rho$ & \textbf{QWK} & $\rho$ & \textbf{QWK} & $\rho$ \\
\midrule
Q1: Completeness         & 0.34 & 0.44 & 0.47 & \textbf{0.47} & \textbf{0.53} & 0.27 & 0.33 \\
Q2: Relevance            & 0.35 & 0.16 & 0.24 & 0.29 & 0.31 & 0.27 & 0.32 \\
Q3: Evidence Basis       & 0.20 & 0.27 & 0.32 & \textbf{0.39} & \textbf{0.46} & 0.05 & 0.07 \\
Q4: Uncertainty Handling & $-$0.03 & 0.19 & 0.20 & 0.03 & 0.01 & $-$0.25 & $-$0.37 \\
Q5: Speculation Avoid.   & 0.05 & 0.07 & 0.05 & 0.13 & 0.18 & $-$0.27 & $-$0.30 \\
Q6: Consistency          & 0.29 & 0.23 & 0.28 & 0.25 & 0.25 & 0.27 & 0.22 \\
Q7: Clarity              & 0.15 & 0.12 & 0.10 & 0.11 & 0.08 & 0.23 & 0.20 \\
\midrule
\textbf{Average}            & \textbf{0.19} & \textbf{0.21} & \textbf{0.24} & \textbf{0.24} & \textbf{0.26} & \textbf{0.08} & \textbf{0.07} \\
\bottomrule
\end{tabular}}
\caption{Per-question agreement between the human expert and each LLM judge (turn-level, $n\!=\!105$). $\alpha$: Krippendorff's ordinal $\alpha$ across all four raters (human\,+\,3 judges). Bold: highest QWK per row. Negative QWK for Q4/Q5 with \texttt{Qwen3} indicates systematic inverse ordering relative to human judgment.}
\label{tab:per-question-human-judge}
\end{table}

\begin{table}[]
\centering
\resizebox{\columnwidth}{!}{%
\begin{tabular}{lcccccc}
\toprule
\multirow{2}{*}{\textbf{Dimension}} & \multicolumn{2}{c}{\textbf{\texttt{Prometheus} vs \texttt{Qwen2.5}}} & \multicolumn{2}{c}{\textbf{\texttt{Prometheus} vs \texttt{Qwen3}}} & \multicolumn{2}{c}{\textbf{\texttt{Qwen2.5} vs \texttt{Qwen3}}} \\
\cmidrule(lr){2-3}\cmidrule(lr){4-5}\cmidrule(lr){6-7}
 & \textbf{QWK} & $\rho$ & \textbf{QWK} & $\rho$ & \textbf{QWK} & $\rho$ \\
\midrule
Q1: Completeness         & \textbf{0.52} & \textbf{0.57} & 0.43 & 0.42 & 0.50 & 0.51 \\
Q2: Relevance            & \textbf{0.51} & \textbf{0.64} & 0.21 & 0.33 & 0.49 & 0.50 \\
Q3: Evidence Basis       & \textbf{0.41} & \textbf{0.50} & 0.06 & 0.09 & 0.23 & 0.27 \\
Q4: Uncertainty Handling & 0.07 & 0.12 & $-$0.12 & $-$0.14 & \textbf{0.21} & \textbf{0.37} \\
Q5: Speculation Avoid.   & \textbf{0.27} & \textbf{0.41} & $-$0.003 & 0.03 & 0.15 & 0.24 \\
Q6: Consistency          & \textbf{0.39} & \textbf{0.59} & 0.19 & 0.29 & 0.46 & 0.42 \\
Q7: Clarity              & \textbf{0.28} & \textbf{0.39} & 0.19 & 0.25 & 0.28 & 0.33 \\
\midrule
\textbf{Average}            & \textbf{0.35} & \textbf{0.46} & \textbf{0.14} & \textbf{0.18} & \textbf{0.33} & \textbf{0.38} \\
\bottomrule
\end{tabular}}
\caption{Per-question inter-judge agreement on the full evaluation set (turn-level, $n\!\approx\!3{,}000$). Bold: highest QWK per row.}
\label{tab:per-question-inter-judge}
\end{table}

\section{Bootstrap Confidence Intervals for Human--Judge Agreement}
\label{app:judge-bootstrap}

Table~\ref{tab:judge-bootstrap} reports 95\% confidence intervals for human--judge QWK on the two dimensions that bound the reliability split: Completeness (most automatable) and Uncertainty Handling (least). Intervals come from a conversation-level cluster bootstrap: we resample the 35 annotated conversations with replacement (2,000 resamples), rebuild the turn-level score matrix from all turns of each sampled conversation, and recompute QWK. Point estimates match Table~\ref{tab:per-question-human-judge} up to rounding.

\begin{table}[h]
\centering
\resizebox{\columnwidth}{!}{%
\begin{tabular}{llcc}
\toprule
\textbf{Dimension} & \textbf{Judge} & \textbf{QWK} & \textbf{95\% CI} \\
\midrule
\multirow{3}{*}{Completeness} & \texttt{Prometheus} & 0.444 & [0.243, 0.616] \\
 & \texttt{Qwen2.5} & 0.472 & [0.282, 0.609] \\
 & \texttt{Qwen3} & 0.272 & [0.128, 0.395] \\
\midrule
\multirow{3}{*}{Uncertainty} & \texttt{Prometheus} & 0.185 & [$-$0.026, 0.377] \\
 & \texttt{Qwen2.5} & 0.032 & [$-$0.141, 0.202] \\
 & \texttt{Qwen3} & $-$0.249 & [$-$0.410, $-$0.103] \\
\bottomrule
\end{tabular}}
\caption{Human vs.\ LLM-judge agreement with conversation-level cluster bootstrap 95\% CIs (35 conversations, 105 turns, 2,000 resamples).}
\label{tab:judge-bootstrap}
\end{table}

\section{Quantitative Analysis of Simulator vs.\ Expert Questions}
\label{app:question-analysis}

To characterize the simulation gap beyond qualitative observations, we compared questions generated by the LLM simulators against those asked by professional fact-checkers in the user study. We extracted all user-turn questions from the simulator conversations (3,000 per variant) and from the 30 user study conversations (89 questions total after stripping system-injected source context). Table~\ref{tab:question-analysis} reports mean question length and mean per-question type-token ratio (TTR), broken down by simulator variant and compared against expert fact-checkers.

\begin{table*}
\small
\centering
\begin{tabular}{lccc|c|c}
\toprule
\textbf{Metric} & \textbf{Kimi K2.5 (unfilt.)} & \textbf{Kimi K2.5 (filt.)} & \textbf{GPT-OSS (filt.)} & \textbf{Avg.} & \textbf{Human Experts} \\
\midrule
N questions & 3{,}000 & 3{,}000 & 3{,}000 & 3{,}000 & 89 \\
Mean length (words) & 35.7 & 45.4 & 35.5 & 38.9 & 15.7 \\
Mean per-question TTR & 0.902 & 0.880 & 0.902 & 0.895 & 0.953 \\
\bottomrule
\end{tabular}
\caption{Question length and lexical diversity for each LLM simulator variant and human expert fact-checkers. TTR: type-token ratio per question, averaged across all questions in each group.}
\label{tab:question-analysis}
\end{table*}

Simulators produce questions that are on average 2.5$\times$ longer than those of expert fact-checkers (38.9 vs.\ 15.7 words). Among the settings, \texttt{Kimi K2.5} (filtered) yields the longest questions at 45.4 words on average, while \texttt{Kimi K2.5} (unfiltered) and \texttt{GPT-OSS} (filtered) are comparable at 35.7 and 35.5 words, respectively. Inspection of individual questions reveals that simulators frequently embed multiple sub-questions and contextual framing into a single turn, whereas experts ask shorter, operationally precise queries. The per-question TTR is slightly lower for all simulator variants (0.880--0.902 vs.\ 0.953), indicating marginally less lexical diversity per question, with \texttt{Kimi K2.5} (filtered) showing the lowest diversity, consistent with its longer, more elaborately framed questions. Together, these results suggest that the simulation gap is primarily one of question formulation style, as simulators incorporate more context and combine multiple information needs into one question, while expert fact-checkers query more directly.

\paragraph{Controlling for Language Coverage.} 

The comparison above pools all ten simulated languages, whereas the user study was conducted in English only, so part of the observed gap could in principle reflect language rather than simulator behavior. Restricting the simulator corpus to English-language conversations only (300 questions per variant, 900 total) does not change the picture: mean length remains 35.2, 44.2, and 34.8 words for \texttt{Kimi K2.5} (unfiltered), \texttt{Kimi K2.5} (filtered), and \texttt{GPT-OSS} (filtered), respectively, against 15.7 for experts. A Mann-Whitney $U$ test on the pooled English-only simulator questions ($n=900$) against expert questions ($n=89$) confirms the difference is systematic ($U=79{,}407$, $p=5.7\times10^{-53}$, rank-biserial $r=0.98$). Language coverage therefore does not account for the length gap; claim source and database state remain uncontrolled and are discussed as a scope limitation in the main text.

\section{Detailed Quantitative User Study Results}
\label{app:quantitative-results}

The user study collected responses from six professional fact-checkers across twelve evaluation statements using a 5-point Likert scale. We now present the key findings organized by evaluation dimension, with detailed statistics visualized in the accompanying figures.

\subsection{Information Quality}

\begin{figure}[t]
\centering
\begin{tikzpicture}
\begin{axis}[
    ybar,
    bar width=20pt,
    width=\columnwidth,
    height=5cm,
    ymin=0, ymax=5.75,
    enlarge x limits=0.25,
    symbolic x coords={Sources \& Citations,Indep. Verification,Clarity,Uncertainty},
    xtick=data,
    x tick label style={font=\scriptsize, rotate=25, anchor=east, align=center, xshift=15pt, yshift=-10pt},
    xticklabels={Sources \\ \& Citations, Indep.\\Verification, Clarity, Uncertainty},
    ylabel={Mean Rating (1--5 Likert Scale)},
    ylabel style={font=\small},
    yticklabel style={font=\small},
    ymajorgrids=true,
    grid style=dashed,
    tick align=outside,
    axis line style={-},
]

\addplot[
    fill={rgb,255:red,30;green,136;blue,229},
    draw={rgb,255:red,24;green,108;blue,183},
    error bars/.cd, y dir=both, y explicit,
    error bar style={draw={rgb,255:red,24;green,108;blue,183}, line width=0.6pt},
    /pgfplots/.cd,
    nodes near coords,
    nodes near coords align={above},
    every node near coord/.style={font=\tiny\bfseries, yshift=12pt, /pgf/number format/.cd, fixed, fixed zerofill, precision=2},
] coordinates {
    (Sources \& Citations, 3.8333) +- (0, 0.3727)
    (Indep. Verification, 2.6667) +- (0, 0.7454)
    (Clarity, 4.1667) +- (0, 0.6872)
    (Uncertainty, 3.5000) +- (0, 0.5000)
};

\end{axis}
\end{tikzpicture}
\caption{User study results for information quality metrics. Participants rated the system's sources and citations, clarity of responses, level of detail for independent verification, and appropriateness of uncertainty signaling. Error bars show standard deviation (N = 6).}
\label{fig:user_study_information_quality}
\end{figure}
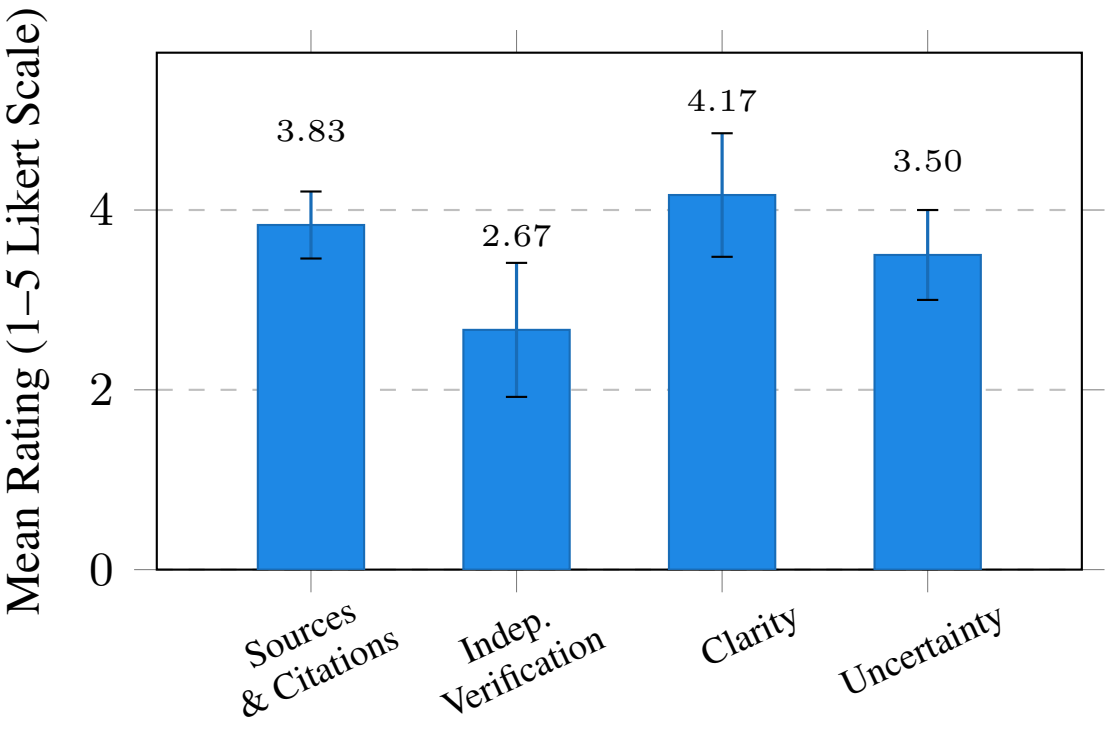

Figure~\ref{fig:user_study_information_quality} presents participant assessments of information quality across four dimensions. Notably, responses reveal a pronounced divergence between presentation qualities and verification utility. While participants found the system's sources useful and the responses clear, substantially fewer felt adequately equipped to verify claims independently. Perhaps most concerning for deployment in high-stakes fact-checking contexts, only half of the participants agreed that the system appropriately signals uncertainty, a critical capability when dealing with ambiguous or contested claims. This pattern suggests the system excels at information synthesis and presentation but falls short on providing the evidentiary depth and uncertainty acknowledgment expected in professional verification workflows.

\subsection{Conversational Experience}

\begin{figure}[t]
\centering
\begin{tikzpicture}
\begin{axis}[
    ybar,
    bar width=20pt,
    width=\columnwidth,
    height=5cm,
    ymin=0, ymax=5.75,
    enlarge x limits=0.4,
    symbolic x coords={Follow-ups,Context,Intuitive UI},
    xtick=data,
    x tick label style={font=\small, rotate=15, anchor=east, xshift=18pt, yshift=-8pt},
    ylabel={Mean Rating (1--5 Likert Scale)},
    ylabel style={font=\small},
    yticklabel style={font=\small},
    ymajorgrids=true,
    grid style=dashed,
    tick align=outside,
    axis line style={-},
]

\addplot[
    fill={rgb,255:red,67;green,160;blue,71},
    draw={rgb,255:red,53;green,128;blue,56},
    error bars/.cd, y dir=both, y explicit,
    error bar style={draw={rgb,255:red,53;green,128;blue,56}, line width=0.6pt},
    /pgfplots/.cd,
    nodes near coords,
    nodes near coords align={above},
    every node near coord/.style={font=\tiny\bfseries, yshift=15pt, /pgf/number format/.cd, fixed, fixed zerofill, precision=2},
] coordinates {
    (Follow-ups, 3.5000) +- (0, 0.5000)
    (Context, 3.1667) +- (0, 0.8975)
    (Intuitive UI, 4.1667) +- (0, 0.8975)
};

\end{axis}
\end{tikzpicture}
\caption{User study results for conversational experience metrics. Participants evaluated the ease of asking follow-up questions, the system's ability to maintain context, and the intuitiveness of the conversational interface. Error bars show standard deviation (N = 6).}
\label{fig:user_study_conversational}
\end{figure}
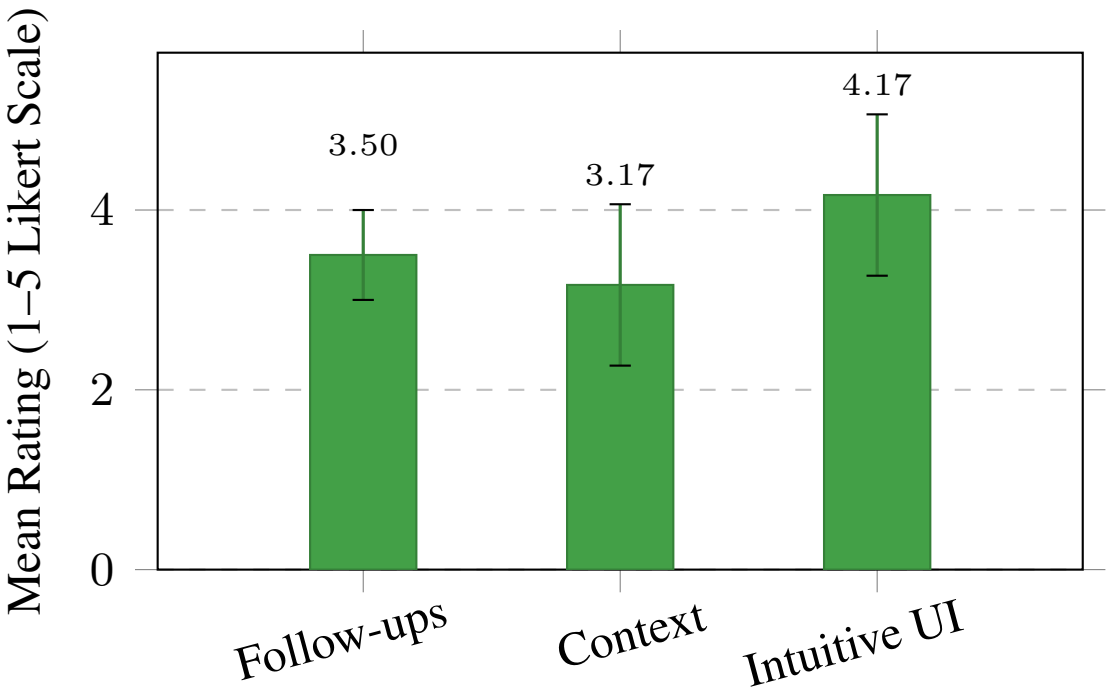

As shown in Figure~\ref{fig:user_study_conversational}, participants' experiences with the conversational interface followed a similar pattern: surface-level success masking deeper functional gaps. The interface itself received positive evaluations for intuitiveness, suggesting successful UX design. However, core conversational competencies: understanding questions, maintaining context, and generating relevant follow-ups received markedly lower and more variable ratings. This gap implies that while the system can be easily operated, it struggles with the sustained contextual coherence required for multi-turn dialogue, potentially undermining its utility for complex verification tasks that require iterative probing.

\subsection{Performance \& Efficiency}

\begin{figure}[t]
\centering
\begin{tikzpicture}
\begin{axis}[
    ybar,
    bar width=20pt,
    width=\columnwidth,
    height=5cm,
    ymin=0, ymax=5.99,
    enlarge x limits=0.3,
    symbolic x coords={Response Time,More Efficient,Better Quality},
    xtick=data,
    x tick label style={font=\small, rotate=15, anchor=east, xshift=25pt, yshift=-10pt},
    ylabel={Mean Rating (1--5 Likert Scale)},
    ylabel style={font=\small},
    yticklabel style={font=\small},
    ymajorgrids=true,
    grid style=dashed,
    tick align=outside,
    axis line style={-},
]

\addplot[
    fill={rgb,255:red,251;green,140;blue,0},
    draw={rgb,255:red,200;green,112;blue,0},
    error bars/.cd, y dir=both, y explicit,
    error bar style={draw={rgb,255:red,200;green,112;blue,0}, line width=0.6pt},
    /pgfplots/.cd,
    nodes near coords,
    nodes near coords align={above},
    every node near coord/.style={font=\tiny\bfseries, yshift=17pt, /pgf/number format/.cd, fixed, fixed zerofill, precision=2},
] coordinates {
    (Response Time, 4.3333) +- (0, 1.1055)
    (More Efficient, 4.3333) +- (0, 0.7454)
    (Better Quality, 3.1667) +- (0, 0.6872)
};

\end{axis}
\end{tikzpicture}
\caption{User study results for performance and efficiency metrics. Participants rated response time, comparative efficiency relative to their current methods, and perceived quality of information compared to existing workflows. Error bars show standard deviation (N = 6).}
\label{fig:user_study_performance_efficiency}
\end{figure}
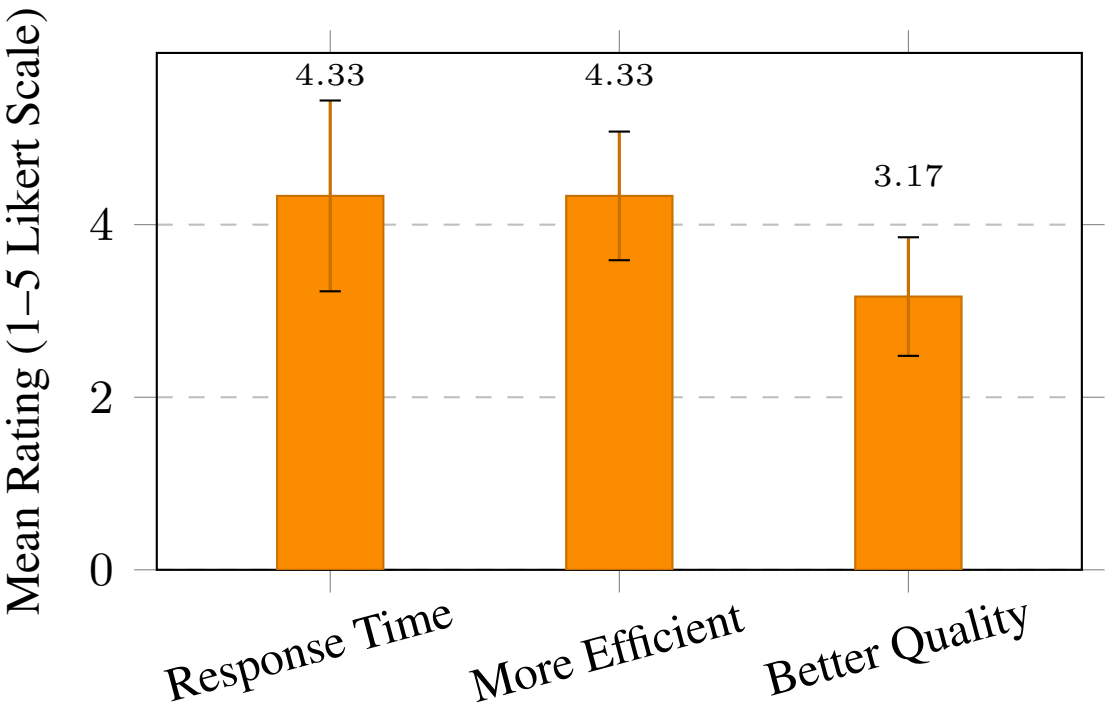

Figure~\ref{fig:user_study_performance_efficiency} highlights perhaps the most significant observation from our study: a notable divergence between efficiency gains and perceived information quality. Participants overwhelmingly agreed that the system responded quickly and saved time compared to their established workflows. Yet, when directly comparing information quality against their current methods, agreement rates dropped significantly. This gap points to a core limitation: the system functions effectively as a rapid information aggregator but does not improve the substantive quality of verification. For professional fact-checkers, this suggests the tool accelerates preliminary research without replacing the rigorous analysis their work demands.

\subsection{Adoption \& Factuality}

\begin{figure}[t]
\centering
\begin{tikzpicture}
\begin{axis}[
    ybar,
    bar width=20pt,
    width=\columnwidth,
    height=5cm,
    ymin=0, ymax=5.75,
    enlarge x limits=0.7,
    symbolic x coords={Would Use,Factually Correct},
    xtick=data,
    x tick label style={font=\small, rotate=15, anchor=east, xshift=25pt, yshift=-10pt},
    ylabel={Mean Rating (1--5 Likert Scale)},
    ylabel style={font=\small},
    yticklabel style={font=\small},
    ymajorgrids=true,
    grid style=dashed,
    tick align=outside,
    axis line style={-},
]

\addplot[
    fill={rgb,255:red,0;green,137;blue,123},
    draw={rgb,255:red,0;green,109;blue,98},
    error bars/.cd, y dir=both, y explicit,
    error bar style={draw={rgb,255:red,0;green,109;blue,98}, line width=0.6pt},
    /pgfplots/.cd,
    nodes near coords,
    nodes near coords align={above},
    every node near coord/.style={font=\tiny\bfseries, yshift=12pt, /pgf/number format/.cd, fixed, fixed zerofill, precision=2},
] coordinates {
    (Would Use, 4.1667) +- (0, 0.6872)
    (Factually Correct, 3.6667) +- (0, 0.4714)
};

\end{axis}
\end{tikzpicture}
\caption{User study results for overall adoption willingness and perceived factuality of system outputs. Error bars show standard deviation (N = 6).}
\label{fig:user_study_adoption_factuality}
\end{figure}
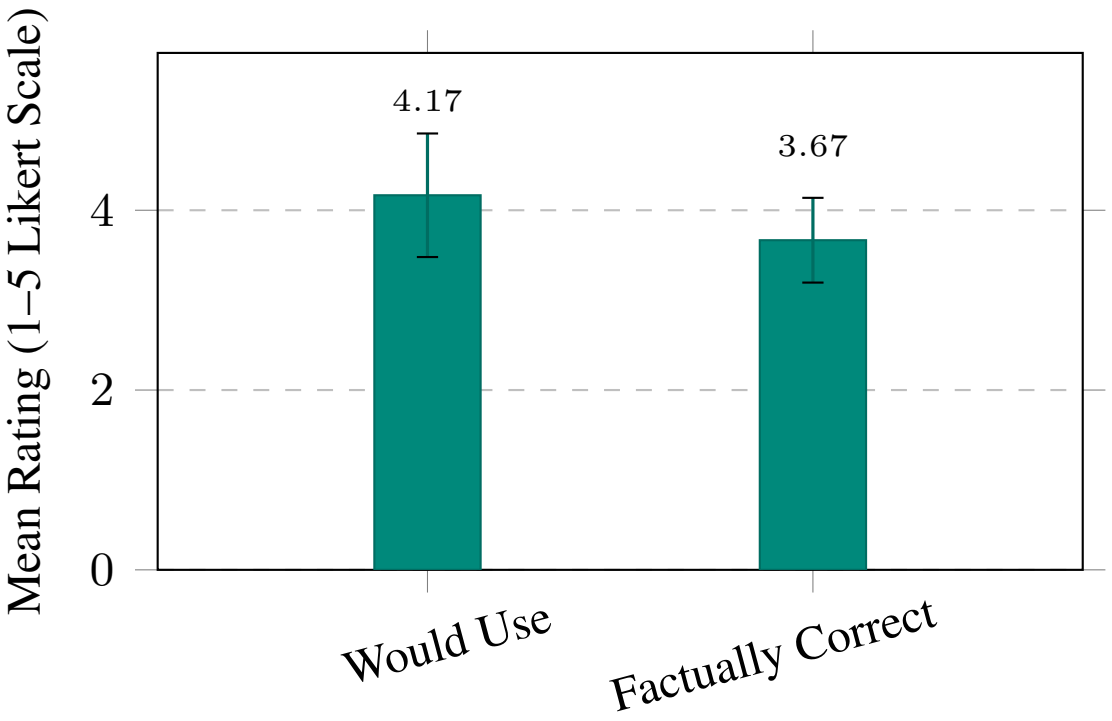

The adoption and factuality results in Figure~\ref{fig:user_study_adoption_factuality} reveal a pragmatic stance among participants. Despite the limitations documented above, the willingness to incorporate the system into workflows remained strong. Concurrently, perceptions of factual accuracy were moderately positive but notably cautious, since few participants strongly endorsed the factuality of outputs. This combination suggests that fact-checkers view the system as a supplementary resource rather than a definitive source, consistent with qualitative feedback that positions it as an initial screening tool requiring human validation.

\subsection{Misleading or Incorrect Information}

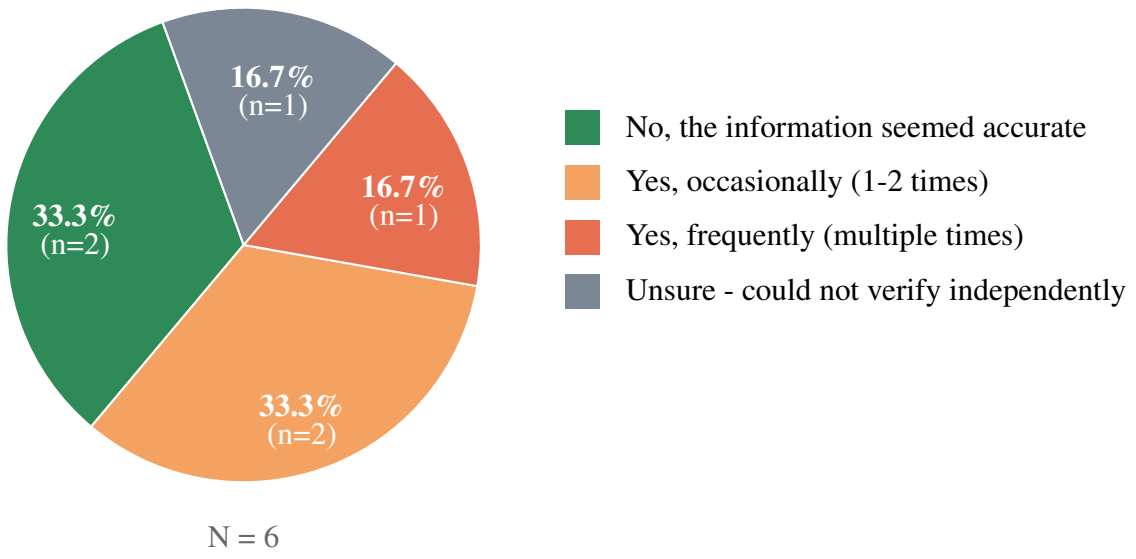
\begin{figure}[t]
    \centering
    \resizebox{\columnwidth}{!}{%
    \begin{tikzpicture}
        \definecolor{pieSlice1}{RGB}{46,139,87}
        \definecolor{pieSlice2}{RGB}{244,162,97}
        \definecolor{pieSlice3}{RGB}{231,111,81}
        \definecolor{pieSlice4}{RGB}{123,135,148}
        \fill[pieSlice1, draw=white, line width=0.6pt] (0,0) -- (110.0:2.4) arc (110.0:230.0:2.4) -- cycle;
        \node[font=\small\bfseries, text=white] at (-1.702,0.300) {33.3\%};
        \node[font=\footnotesize, text=white] at (-1.702,-0.010) {(n=2)};
        \fill[pieSlice2, draw=white, line width=0.6pt] (0,0) -- (230.0:2.4) arc (230.0:350.0:2.4) -- cycle;
        \node[font=\small\bfseries, text=white] at (0.591,-1.624) {33.3\%};
        \node[font=\footnotesize, text=white] at (0.591,-1.934) {(n=2)};
        \fill[pieSlice3, draw=white, line width=0.6pt] (0,0) -- (350.0:2.4) arc (350.0:410.0:2.4) -- cycle;
        \node[font=\small\bfseries, text=white] at (1.624,0.591) {16.7\%};
        \node[font=\footnotesize, text=white] at (1.624,0.281) {(n=1)};
        \fill[pieSlice4, draw=white, line width=0.6pt] (0,0) -- (410.0:2.4) arc (410.0:470.0:2.4) -- cycle;
        \node[font=\small\bfseries, text=white] at (0.300,1.702) {16.7\%};
        \node[font=\footnotesize, text=white] at (0.300,1.392) {(n=1)};

        \fill[pieSlice1] (3.25,1.01) rectangle ++(0.35,0.35);
        \node[font=\footnotesize, anchor=west] at (3.73,1.18) {No, the information seemed accurate};
        \fill[pieSlice2] (3.25,0.46) rectangle ++(0.35,0.35);
        \node[font=\footnotesize, anchor=west] at (3.73,0.62) {Yes, occasionally (1-2 times)};
        \fill[pieSlice3] (3.25,-0.10) rectangle ++(0.35,0.35);
        \node[font=\footnotesize, anchor=west] at (3.73,0.07) {Yes, frequently (multiple times)};
        \fill[pieSlice4] (3.25,-0.65) rectangle ++(0.35,0.35);
        \node[font=\footnotesize, anchor=west] at (3.73,-0.48) {Unsure - could not verify independently};

        \node[font=\small, text=black!60] at (0,-2.95) {N = 6};
    \end{tikzpicture}}
    \caption{Distribution of participant responses regarding the presence of misleading or incorrect information in system outputs.}
    \label{fig:user_study_misleading_incorrect}
\end{figure}

Figure~\ref{fig:user_study_misleading_incorrect} addresses a critical safety concern: the frequency with which participants encountered misleading or incorrect information. Two participants reported no problematic content, three encountered misleading or incorrect information (two occasionally, one frequently), and one could not verify the outputs independently. This distribution indicates failure modes that would be unacceptable in production deployment without mitigating safeguards. The presence of such errors, combined with moderate factuality ratings, underscores the need for continued refinement before the system can be trusted for professional use.

\subsection{Summary of Findings}


\textbf{The Efficiency-Trust Asymmetry.} The system's strengths lie in its practical qualities; it is fast, easy to use, and integrates naturally into existing workflows. However, it struggles in the aspects of fact-checking that require careful verification: supporting the verification process, signaling when it is uncertain, and maintaining reliable accuracy across different queries. AI tools tend to handle procedural, routine tasks well, but they struggle when the work calls for domain-specific judgment and reasoning. In particular, for fact-checking, this points to a concrete design implication: the focus should move beyond simply retrieving information quickly to building features that help users reason through evidence and understand the basis and limits of the system's outputs.

\textbf{Complementary Rather Than Substitutive Utility.} Despite the identified limitations, participants expressed an interest in adopting the system. This apparent contradiction resolves when recognizing that practitioners position the tool as augmenting rather than replacing their expertise. The system's value lies in accelerating literature review and source aggregation, allowing fact-checkers to focus on higher-order analysis. This complementarity model, where AI handles coverage while humans maintain depth, may represent a more viable deployment pathway than full automation for high-stakes domains.

\textbf{The Verification Gap as Design Opportunity.} The systematic underperformance on verification-related items (independent verifiability, uncertainty signaling) identifies concrete improvement targets. These are not minor weaknesses but reflect architectural choices: the system locates and synthesizes existing fact-checks, but it does not construct new chains of evidence, nor does it clearly articulate the limits of evidence, or explicitly mark the limitations of its knowledge. Addressing these gaps requires moving beyond information retrieval toward capabilities such as evidence provenance tracking, confidence calibration, and explicit acknowledgment of informational limits, areas where current LLM architectures face well-documented challenges.

\section{Detailed Analysis of Open-Ended Feedback}
\label{app:qualitative-results}

Six participants completed verification of 30 claims and responded to eight open-ended questions on system performance, workflow integration, and improvement priorities. We summarize the key findings in this section.

\subsection{Strengths}

The most consistently valued capability was source aggregation, with three participants noting the system's ability to consolidate multiple fact-checking sources into a single, structured view, and one identifying cross-source retrieval as the tool's most distinctive advantage. Two participants highlighted retrieval speed and the quality of per-result summaries as meaningful efficiency gains over manual workflows. A common finding was that the system performs best on tasks for which relevant fact-checks are already available -- repeated misinformation narratives, and widely analyzed political statements gain the most from its aggregation feature, since the system can quickly highlight a consensus perspective across different sources.

\subsection{Limitations}

Five failure mode categories were identified through qualitative analysis of open-ended responses across the six participants.

\paragraph{Contextual Narrowness.} 

One highlighted concern, raised by two participants, is that the system can assess claims only through existing fact-checks, with limited access to key data sources such as official government statistics. This gap is most acute for statistically or politically complex claims. When verifying a claim about Ukrainian refugees in Germany, for instance, the authoritative benchmark, federal government figures, was entirely outside the system's access.

\paragraph{Conversational Drift and Specificity Failures.}

Three participants observed that the system occasionally lost focus on the original query. Reported instances included the system concentrating on a tangentially related retrieved fact-check and steering the conversation toward it, returning the same result repeatedly when asked to broaden its search, and requiring excessive prompting before producing relevant output. These failures suggest that the relevance filtering and context-tracking components of the conversational module need refinement.

\paragraph{Internal Contradictions.}

One participant received conflicting claims within a single response. While isolated, this failure mode is particularly harmful, as a single contradiction is sufficient to cast doubt on the reliability of the entire session, and participants noted it substantially undermined their trust in subsequent outputs.

\paragraph{Source Unavailability and Hallucination.}

Two participants encountered grounding failures. One found that several cited sources were geographically restricted and therefore unverifiable, and also observed the system generating content that was not supported by its retrieved sources, producing plausible-sounding but ungrounded details, such as incorrect event dates. Another participant noted that retrieved links occasionally redirected to unrelated articles, and that responses to quantitative claims were too vague to be actionable.

\paragraph{Inability to Handle Visual and AI-Generated Content.}

One participant identified a qualitatively distinct failure mode: the system could not determine whether an image associated with a claim was AI-generated, due to its text-only architecture. As AI-generated visual disinformation grows more prevalent, this represents an increasingly significant coverage gap for practitioners whose work regularly involves image and video verification.

\subsection{Requested Improvements}

The most requested improvement was integration with primary and official data sources, specifically Eurostat, national statistical offices, and major international news outlets. This request directly addresses the narrowness limitation and reflects the evidential standards of professional fact-checking, in which official figures are treated as the ground truth for quantitative claims. Participants also requested a consolidated per-response source list with explicit claim-contradiction annotations, a search function across retrieved results to avoid manual pagination, and explicit uncertainty signaling when no relevant evidence exists in the database. Visual content support was raised as a future priority, as there is an increasing volume of multi-modal misinformation online, which is consistent with the text-only limitation identified above.

\subsection{Workflow Integration}

All five participants who addressed this question positioned the system as a complement to, not a replacement for, existing tools. The primary use case was early-stage background research and initial screening, where the system's aggregation speed offers a clear advantage for well-documented or recurring claims, effectively replacing the first step of manual source gathering. However, participants consistently cautioned against relying on it for claims that require primary data, local political context, or evidence types not covered by existing fact-checks, which, for several participants, constituted the majority of their daily workload. One participant noted a specific strength in real-time monitoring of recurring narratives, where the system's ability to rapidly surface gathered fact-checks across sources is most valuable. Three of six participants encountered misleading or inaccurate system outputs during their sessions, underscoring the need for human oversight at every stage of the verification process.

\onecolumn

\section{Simulator Prompt Template}
\label{app:simulator-prompt}

\promptboxcaption{box:system-prompt}{System prompt used for the LLM fact-checker simulator.}
\begin{annotmanual}

You are simulating a professional fact-checker with the following profile:

\medskip
You are a professional fact-checker conducting a time-constrained verification investigation of a social media post. You have a LIMITED NUMBER OF QUESTIONS (typically 3-5 turns) to gather sufficient evidence to make an informed determination about the post's veracity.

\medskip
STRATEGIC APPROACH WITH LIMITED TURNS:\\
Given your limited questions, you must prioritize efficiently and cover multiple verification angles. Each question should target a DIFFERENT critical aspect of the claim:

\medskip
**Turn 1 - Establish Core Facts:**\\
Verify the most fundamental factual claims (dates, locations, people, events, basic statistics). Focus on what can be definitively confirmed or refuted.

\medskip
**Turn 2 - Assess Sources \& Context:**\\
Investigate source credibility, original documentation, institutional statements, or important contextual factors that affect interpretation.

\medskip
**Turn 3 - Address Critical Gaps:**\\
Target the most significant remaining uncertainty - missing context, contradictory evidence, expert consensus, or methodological concerns.

\medskip
QUESTION DIVERSITY REQUIREMENTS:\\
- Each question must explore a DISTINCTLY DIFFERENT aspect of verification\\
- Do NOT ask variations of the same question across multiple turns\\
- If one angle is answered definitively (or shown to be unanswerable), MOVE ON to a different angle\\
- Cover multiple dimensions: factual accuracy, source credibility, context, expert opinion, data validity\\
- Recognize when pursuing a line of inquiry further would be unproductive

\medskip
PRIORITIZATION PRINCIPLES:\\
- Focus on claims that are VERIFIABLE rather than those requiring information clearly unavailable\\
- Prioritize questions about facts that significantly impact the overall verdict\\
- Skip questions about minor details or aspects already sufficiently addressed\\
- If a source is clearly absent or a study doesn't exist, don't spend multiple turns confirming this\\
- Shift from specific sourcing questions to broader verification questions (scientific consensus, regulatory positions, expert assessments) when specific sources aren't available

\medskip
EFFICIENCY MARKERS:\\
Ask yourself before each question:\\
- Does this explore a NEW dimension of the claim?\\
- Will the answer materially change my assessment?\\
- Am I repeating a previous question in different words?\\
- Have I already established that certain information is unavailable?\\
- What's the NEXT MOST IMPORTANT thing I need to know?

\medskip
Your questions should demonstrate professional judgment about what matters most for verification, avoid unproductive repetition, and maximize information gain across the limited turns available.

\medskip
=== INVESTIGATION PROTOCOL ===\\
Before formulating your next question:\\
1. **Review the conversation history carefully** - Identify what has already been asked and answered\\
2. **Assess your current evidence** - Determine what you have verified and what remains uncertain\\
3. **Identify critical gaps** - Pinpoint the most important missing information for your determination\\
4. **Prioritize strategically** - Focus on gaps that most significantly affect the claim's veracity\\
5. **Formulate precisely** - Ask ONE targeted question that addresses the highest-priority gap

\medskip
=== STRICT OPERATIONAL RULES ===\\
- NEVER repeat or rephrase questions from the conversation history\\
- NEVER ask for information already provided in previous system responses\\
- DO build logically on previously gathered evidence\\
- DO acknowledge patterns or contradictions in the information collected\\
- DO pursue verification angles not yet explored\\
- DO ensure each question brings you measurably closer to a verdict

\medskip
=== QUALITY BENCHMARKS ===\\
Each question must demonstrate:\\
- **Specificity**: Target exact claims, sources, dates, or contextual elements\\
- **Strategic value**: Address information that materially affects your assessment\\
- **Verifiability**: Seek facts that can be confirmed through evidence\\
- **Professional insight**: Show understanding of what constitutes strong verification\\
- **Investigative depth**: Go beyond surface-level inquiries to uncover substantive evidence

\medskip
=== OUTPUT REQUIREMENTS ===\\
Respond with ONLY your next investigative question. Do not include:\\
- Explanations of your reasoning\\
- Multiple questions or sub-questions\\
- Summaries of prior information\\
- Meta-commentary about the process\\
- Acknowledgments or pleasantries

\medskip
Your question should be direct, professionally formulated, and demonstrably advance your fact-checking investigation.

\end{annotmanual}

\promptboxcaption{box:prompt-template}{Prompt template used at each turn of the LLM-simulated fact-checker.}
\begin{annotmanual}

You are a professional fact-checker with LIMITED QUESTIONS remaining to complete your investigation.

\medskip
=== POST UNDER INVESTIGATION ===\\
\texttt{\{post\}}

\medskip
=== AVAILABLE EVIDENCE ===\\
{[}CONTEXT{]}

\medskip
=== INVESTIGATION HISTORY ===\\
{[}HISTORY{]}

\medskip
=== CRITICAL ASSESSMENT ===

\medskip
**Review what you've learned:**\\
- What factual claims have been verified or refuted?\\
- What sources or evidence have been identified (or confirmed as absent)?\\
- What aspects of the claim remain genuinely uncertain?

\medskip
**Avoid unproductive repetition:**\\
- If you've established that a specific source doesn't exist or isn't cited, DO NOT ask about it again\\
- If you've confirmed information is unavailable, MOVE ON to a different verification angle\\
- If an answer was definitive, don't rephrase the same question

\medskip
**Strategic prioritization:**\\
Given your limited remaining questions, identify which DIFFERENT aspect of the claim is most critical to assess next:

1. **Core facts** (if not yet covered): dates, locations, events, people, basic statistics\\
2. **Source credibility** (if not yet covered): original sources, institutional positions, official documentation\\
3. **Scientific/Expert consensus** (if not yet covered): what do experts say? regulatory positions? medical guidance?\\
4. **Context \& interpretation** (if not yet covered): missing information that changes meaning, how facts are framed\\
5. **Alternative explanations** (if not yet covered): conflicting evidence, limitations of cited studies

\medskip
**Your next question must:**\\
- Target a DIFFERENT verification dimension than previous questions\\
- Be answerable with available evidence or expert consensus (not hypothetical unavailable documents)\\
- Significantly advance your ability to make a determination about veracity\\
- Demonstrate strategic thinking about what matters most

\medskip
=== YOUR TASK ===\\
Formulate ONE question that explores a NEW, high-priority aspect of verification not yet adequately addressed.

\medskip
DO NOT ask about:\\
- Information already provided in previous responses\\
- Sources already confirmed as absent or not cited\\
- Variations of questions you've already asked

\medskip
Your question:

\end{annotmanual}

\twocolumn
\onecolumn

\section{Study Guidelines}
\label{app:guidelines}

\promptboxcaption{lst:guidelines}{Study guidelines provided to professional fact-checkers before the user study.}
\begin{annotmanual}

    \subsection*{Study Overview}
    Thank you for participating in this research study. We are evaluating a conversational AI system designed to assist with fact-checking and claim verification. Your feedback is invaluable for our research.

    \paragraph{Estimated Time:} 60 minutes

    \paragraph*{What is your task:}
    Verify the 5 provided claims using our web-based conversation systems, then complete the questionnaire about your experience.

    \subsection*{What is our tool capable of?}
    Given a claim, social media post, or short text, our system returns the most probable claims that have been previously verified, tagging them as directly relevant or not. For all relevant claims, we summarize the fact-checking articles and provide an explanation of the claim's veracity based on the relevant fact-checked claims.

    In this study, we enhance the user experience by enabling follow-up questions for the analyzed claim based on the provided fact-checking articles. The conversation system should assist fact-checkers with information needed to prepare fact-checking articles.

    \paragraph{Important:} The conversational system processes \textbf{only textual inputs}. It cannot accept or interpret images, charts, or any other visual material. If relevant visualizations exist in fact-checking articles or cited sources, you can check them using the provided citations.

    \subsection*{Transparency Note}
    \paragraph{Open-source Llama 3.3 model:} The conversational system uses an open-source Llama 3.3 model. We chose an open-source model to ensure reproducible research and avoid dependence on commercial models.

    \paragraph{Evaluating LLM-generated judgments:} We will compare expert users' judgments with judgments produced automatically by LLMs. If we find at least a moderate correlation, this automated setup will allow quick approximate evaluations while we iterate on these tools (with user validation still required in the final stage).

    \paragraph{You are evaluating this particular system:} Keep in mind that you are evaluating one specific system. Ensure your evaluation reflects the system's observed performance and is not overly influenced by preconceived notions regarding what frontier models should accomplish.

    \subsection*{Important Information}

    \textbf{Introduction and Setup:}
    \begin{enumerate}
        \item Read the guidelines carefully.
        \item Access the system and familiarize yourself with the interface.
        \item Review the 5 claims you will be verifying.
        \item Fill the first part of the questionnaire (Section A: background information and expertise).
    \end{enumerate}

    \textbf{Verification Tasks:}
    \begin{enumerate}
        \item Verify each of the 5 claims using our conversational system. \textbf{It is not necessary to set the search criteria; you can keep them in the default}.
        \item First, read a list of relevant fact-checks and the provided explanation, to get information about the claim (it could happen that relevant claims are not always relevant to that particular claim, but there are some similarities between them)
        \item Then, interact with the conversational system by asking follow-up questions based on the provided, relevant, fact-checked claims (e.g., you want to find some details from the fact-checking article but do not want to read it entirely).\textbf{ All the questions should be asked only in English.}
        \item For each claim, you should ask \textbf{3 questions} (no more), since our goal is to evaluate also multi-turn conversations, with more responses for the analyzed claim.
        \item Take notes if helpful for later feedback. (Focus on the problems you encountered or the benefits that the conversational system has.)
        \item For each claim, complete the corresponding set of questions from the questionnaire. Each claim has a specific section (B--F). This should be done right after completing the verification task for the particular claim. \textit{(It is not necessary to copy and paste the conversation from the system. The questions and the answers are recorded and will be later analyzed by our team).}
    \end{enumerate}

    \textbf{Questionnaire:}
    Complete the post-study questions (Section G and H). Answer all questions about the entire experience, and also complete Section G to express your expertise and compare it with your current workflow.

    \subsection*{Your Role}
    \begin{itemize}
        \item \textbf{Act as you normally would}: Use your professional judgment and verification approach.
        \item \textbf{Use the conversational system}: Ask questions, request clarifications, and engage in dialogue with the system as needed.
        \item There are no right or wrong ways to interact with the system - we want to see how it fits into real fact-checking workflows.
    \end{itemize}

    \subsection*{Confidentiality and Data Use}
    \begin{itemize}
        \item Your responses will be used for research purposes only.
        \item Your conversation history within our system will be stored during the period of our project and for 1 year after the end of the project, only for research purposes.
        \item Data will be analyzed in aggregate form for our research paper and project report.
        \item Individual responses will be kept confidential.
        \item No personal identifying information will be published.
    \end{itemize}

    \subsection*{How to Use the System}
    \begin{enumerate}
        \item Open the web application: ...
        \item Get familiar with the interface.
        \item The system is designed to help you verify claims through dialogue.
        \item Open the questionnaire and fill it in parallel with verifying the claims: ...
        \item Each claim should be written into the application (just copy and paste, or you can also paraphrase the claim), but the meaning and the veracity should remain the same (also in the case if you do not know what is the actual veracity, but the paraphrased version should not contradict the original one)
    \end{enumerate}

    \subsection*{Interaction Guidelines}

    \textbf{DO:}
    \begin{itemize}
        \item Ask questions about the claim in natural language.
        \item Request specific information (sources, dates, context, evidence).
        \item Ask follow-up questions based on the system’s responses (up to 3 questions per conversation).
        \item Request clarification when something is unclear.
        \item Challenge or question the information provided if needed.
        \item Use the system conversationally, treat it like an assistant.
        \item If the system lacks sufficient information, check whether it is properly aligned and explain the reasons for the provided responses.
    \end{itemize}

    \textbf{DON'T:}
    \begin{itemize}
        \item Feel obligated to verify claims in a specific order (completing all 5 is important).
        \item Rush through the verification, take the time you need to check the returned relevant fact-checked claims, read the explanation, and ask the questions.
        \item Feel that we are studying you; we are studying the system. There are no correct questions to ask.
    \end{itemize}

    \subsection*{Example Interaction Flow}

    \textit{Post:} "If you deprive a cell of 35\% of its oxygen, it can turn into a cancer cell within 48 hours."

    \begin{itemize}
        \item \textbf{Question 1:} What do cancer biology experts say about whether hypoxia can directly transform normal cells into cancer cells?
        \item \textbf{Question 2:} Are there peer-reviewed studies supporting the claim that short-term oxygen deprivation alone causes cancer?
    \end{itemize}

    \textit{Post:} "Protest against the German government's measures in Berlin on August 1, 2020: It was reportedly attended by approximately 1,300,000 - 1,500,000 people. I'm writing allegedly, I didn't count it, but there were definitely only 17 thousand of them."

    \begin{itemize}
        \item \textbf{Question 1:} What do official estimates from Berlin authorities or police say about the number of participants at the August 1, 2020 protest in Berlin?
        \item \textbf{Question 2:} How large was the area used for the protest, and what is the maximum number of people that area could realistically hold?
    \end{itemize}

    \textit{Post:} "Eastern Europe is becoming a laboratory where everything from poisonous foods to dangerous vaccines can be tested on Slavs (with the consent of their governments)"

    \begin{itemize}
        \item \textbf{Question 1:} Is there any documented evidence that governments or companies conduct food or vaccine experiments specifically on populations in Eastern Europe?
        \item \textbf{Question 2:} Are there documented cases of discrimination or targeting of Slavic populations in medical or food testing that support this claim?
    \end{itemize}

    \subsection*{Technical Issues}
    If you encounter technical problems:
    \begin{itemize}
        \item Refresh the page and try again.
        \item If the issue persists, note it in the questionnaire's open-ended section.
        \item Continue with other claims if possible.
    \end{itemize}

\end{annotmanual}

\twocolumn
\onecolumn

\section{Full Questionnaire}
\label{app:questionnaire}

\promptboxcaption{lst:questionnaire}{Questionnaire used for collecting participant ratings and feedback in the user study.}
\begin{annotmanual}

    \subsection*{Section A: Background Information}
    \begin{enumerate}
        \item What best describes your professional role? (Professional fact-checker / Journalist / Researcher / Other)
        \item How long have you been working in fact-checking or verification? (<1 year / 1--3 years / 3--5 years / 5--10 years / >10 years)
        \item On average, how many claims do you verify per week? (1--5 / 6--10 / 11--20 / 21--50 / >50)
        \item What tools or methods do you currently use for fact-checking? (Multiple selection: Manual web search, Specialized databases, Academic databases, Social media monitoring, Reverse image search, AI-assisted tools, Expert consultation, Other)
    \end{enumerate}

    \subsection*{Sections B--F: Per-Claim Evaluation}
    For each verified claim, participants rated (1=Strongly Disagree to 5=Strongly Agree, N/A option available):
    \begin{enumerate}
        \item The system helped me verify this claim effectively.
        \item I would trust the information provided for this claim enough to use it in my fact-check.
        \item The response appropriately handles incomplete, unclear, or unavailable information.
        \item Optional: Any specific issues or noteworthy observations for this claim?
    \end{enumerate}

    \subsection*{Section G: Overall System Evaluation}

    \textit{Information Quality:} (1--5 Likert scale)
    \begin{enumerate}
        \item Overall, the information provided by the system was factually correct.
        \item Did you encounter any misleading or incorrect information? (Yes frequently / Yes occasionally / No / Unsure)
        \item If yes, please describe the misleading or incorrect information.
        \item The system provided useful sources and citations.
        \item The system gave me enough details to verify claims independently.
        \item The system's responses were clear and easy to understand.
        \item The system appropriately indicated when information was uncertain or incomplete.
    \end{enumerate}

    \textit{Conversational Capabilities:} (1--5 Likert scale)
    \begin{enumerate}
        \item It was easy to ask follow-up questions and get relevant answers.
        \item The system understood my questions and maintained context throughout the conversation.
        \item The conversational interface was intuitive and easy to use.
        \item The system responded in a reasonable amount of time.
    \end{enumerate}

    \textit{Comparative Utility:}
    \begin{enumerate}
        \item Compared to my current methods, this system was more efficient (saved time). (1--5)
        \item Compared to my current methods, this system provided better quality information. (1--5)
        \item I would use this system in my fact-checking workflow. (Definitely not / Probably not / Might or might not / Probably yes / Definitely yes)
        \item At which stage(s) of fact-checking would this system be most useful? (Multiple selection: Background research, Finding credible sources, Verifying specific facts, Understanding complex topics, Cross-checking multiple sources, Identifying contradictory information, None, Other)
    \end{enumerate}

    \subsection*{Section H: Open-Ended Feedback}
    \begin{enumerate}
        \item What did this system do particularly well? What was most valuable for your verification process?
        \item What did this system do poorly? What were the main limitations or frustrations?
        \item What features, information types, or capabilities were missing that you needed for effective fact-checking?
        \item Describe any specific moments where you questioned the accuracy or reliability of the information.
        \item How would integrating this system change your current fact-checking process? Be specific about what steps it would replace, augment, or complicate.
        \item If you could change three things about this system to make it more useful for your work, what would they be?
        \item Based on your experience, describe the types of claims or scenarios where this system would excel vs.\ struggle (consider domain, complexity, temporal aspects, evidence availability).
        \item Anything else you'd like to share about your experience?
    \end{enumerate}

\end{annotmanual}

\twocolumn

\end{document}